\documentclass[10pt,twocolumn,letterpaper]{article}
\usepackage[pagenumbers]{cvpr}
\usepackage[T1]{fontenc}
\usepackage{times,amsmath,amssymb,booktabs,array,graphicx,longtable,float}
\usepackage{placeins}
\usepackage{balance}
\usepackage[breaklinks,colorlinks,allcolors=blue]{hyperref}
\usepackage[capitalize]{cleveref}
\title{SplatAtlas: A Reusable State-Level Benchmark\\for Gaussian Splatting}
\author{Xuan Lin\textsuperscript{1}, Qingshan Xu\textsuperscript{2}, Yuexin Ma\textsuperscript{3}, Chang Tang\textsuperscript{4}, Kun Sun\textsuperscript{1}\\[2pt]
{\small \textsuperscript{1}\kern0.12em China University of Geosciences (Wuhan)\quad \textsuperscript{2}\kern0.12em University of Science and Technology of China}\\
{\small \textsuperscript{3}\kern0.12em ShanghaiTech University\quad \textsuperscript{4}\kern0.12em Huazhong University of Science and Technology}}

\date{}
\hypersetup{pdftitle={SplatAtlas: A Reusable State-Level Benchmark for Gaussian Splatting},pdfauthor={Xuan Lin, Qingshan Xu, Yuexin Ma, Chang Tang, Kun Sun}}
\begin{document}
\maketitle
\begin{figure*}[!t]\centering
\includegraphics[width=\textwidth]{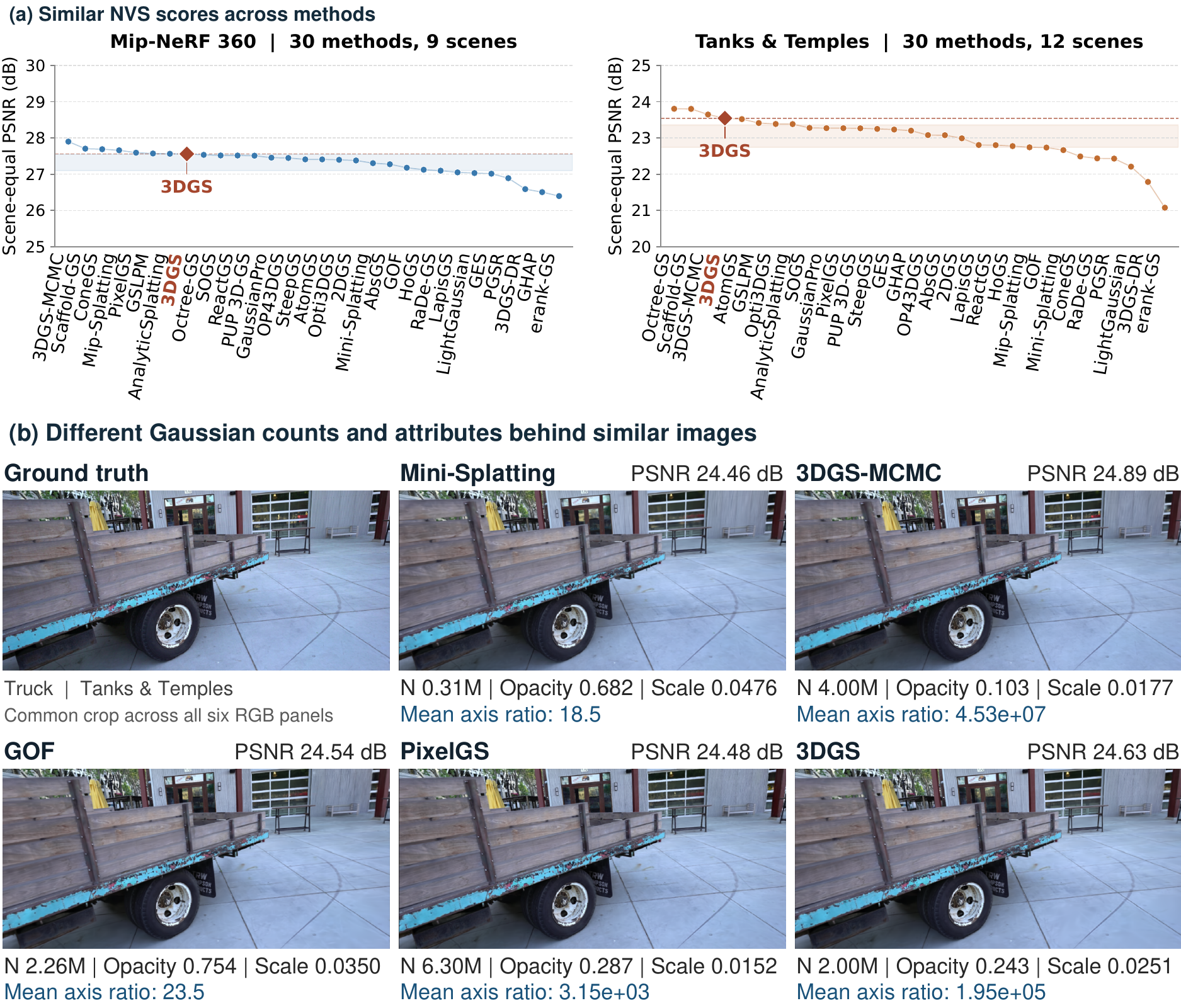}
\caption{Similar NVS scores, different Gaussian representations. Top: scene-equal rankings on Mip-NeRF 360 and Tanks \& Temples, each over a 5\,dB vertical span, with 3DGS highlighted. Bottom: five methods on Truck achieve 24.46--24.89\,dB PSNR with 0.31--6.30 million Gaussians and markedly different opacity, scale, and axis ratio.}\label{fig:truck_native}\label{fig:resource1}
\end{figure*}
\begin{abstract}
Different Gaussian splatting methods often achieve similar novel-view synthesis (NVS) quality under common evaluation. Their trained Gaussian representations, however, can differ substantially. We build SplatAtlas, comparing 30 methods on 31 common scenes across four datasets and linking 930 trained states to saved training histories, rendering records, and measurements. We find that these representation differences show method-specific patterns that recur across scenes, despite similar image quality. SplatAtlas provides reusable states and records for studying these cross-scene patterns beyond image scores.
\end{abstract}
\section{Introduction}

3D Gaussian splatting (3DGS) introduced an explicit Gaussian scene representation for real-time novel-view synthesis (NVS) \cite{kerbl2023gs}. Since then, extensive research has made substantial progress in surface reconstruction, model compression, and rendering efficiency \cite{bagdasarian2025gszip,liu2025splatwizard,xu2025surfacesurvey}, and many methods report NVS quality improvements over 3DGS or related baselines. Under common evaluation, however, these subsequent methods show no clear overall improvement in NVS performance with publication year. Their image quality is often similar. Their trained representations nevertheless differ substantially in Gaussian count, opacity, shape, and spatial allocation. We compare these differences across methods and scenes and examine how the Gaussian sets contribute to rendering and respond to deletion.

We build SplatAtlas by running 30 Gaussian splatting methods on 31 common scenes across four datasets. This yields a complete matrix of 930 method--scene training results for direct same-scene comparisons. Under common evaluation, we compute the PSNR interquartile range across methods within each scene. The median of these ranges is just 0.575\,dB, with 28 of 31 scenes below 1\,dB. The benchmark records image quality and model size and retains training trajectories, intermediate checkpoints, final native representations, and their rendering conditions. Researchers can track representation changes during training, restore and rerender saved states, and analyze spatial allocation, rendering contributions, and responses to fixed-state edits. An extensible method interface lets new methods enter the same training, state restoration, rendering, and measurement workflows.

Even at similar NVS quality, Gaussian representations differ in ways that recur across scenes. Differences between scenes dominate variation in NVS scores, whereas differences between methods largely explain variation in opacity and axis ratio. Across scenes, opacity retains relatively stable numerical levels for each method. Axis ratio retains relatively stable method rankings across scenes. Gaussian count and scale can be predicted by applying method-specific multipliers to a scene reference. These cross-scene patterns help predict representation attributes on held-out scenes, despite similar NVS quality.

Within the same scene, methods share spatial allocation structure but retain substantial local differences. We examine eligible method pairs that rank the same fixed region pair in opposite orders by Gaussian count. After native projection and visibility weighting, the visible-contribution order agreement is 92.48\%, with scenes weighted equally. A method's historical deletion responses from other scenes also predict its image changes after deletion in a held-out scene more accurately than the count calibration shared across methods. This advantage varies with deletion strength.

\section{Related Work}

\subsection{Benchmarks and Reusable Resources}

NerfBaselines provides a unified NVS evaluation platform for NeRF and Gaussian splatting, addressing inconsistent evaluation protocols, reproduction of original implementations, and comparability of results. It also provides checkpoints and test renders \cite{kulhanek2024nerfbaselines}. nvs-bench provides a common procedure for evaluating new methods, while the 3DGS Renderer Benchmark compares renderer performance under common test conditions \cite{rendererbenchmark,nvsbench}. Nerfstudio and gsplat provide software infrastructure for developing and evaluating radiance field methods \cite{tancik2023nerfstudio,ye2024gsplat}.

Some resources focus on compression. Splatwizard standardizes evaluation of Gaussian compression methods, while GSCodec Studio provides modular reconstruction, compression, and rendering for static and dynamic Gaussian representations \cite{li2025gscodec,liu2025splatwizard}. 3DGS.zip collects and compares published compression results, and GausPcc-1K supports benchmarking Gaussian point cloud compression \cite{bagdasarian2025gszip,wang2025gauspcc}.

Other benchmarks organize data around perceptual quality or reuse of exported scenes. 3DGS-IEval-15K evaluates images rendered from compressed representations, while MUGSQA, GS-QA, and 3DGS-QA provide subjective quality data for Gaussian splatting \cite{chen2026mugsqa,martin2025gsqa,wan2026perceptual,xing2025ieval}. D3DGS Benchmark provides dynamic Gaussian sequences and cameras, and SceneSplat++ collects Gaussian scenes for language-based 3D understanding \cite{ma2025scenesplatpp,wang2026robust}.

SplatAtlas links comparable NVS results to the reusable training states that produced them (\cref{tab:resource_landscape}). Organized across methods and scenes, the benchmark connects image scores and trained models to measurements of primitive organization, rendering contributions, and responses to fixed-state edits. Researchers can thus compare how different training methods organize the same scene and study the behavior of these representations across scenes.

\subsection{Gaussian Attributes and Spatial Organization}

The original 3DGS adjusts Gaussian counts through adaptive density control \cite{kerbl2023gs}. Subsequent work uses different sampling, growth, and pruning strategies to change Gaussian counts and positions, including 3DGS-MCMC, Mini-Splatting, PixelGS, LightGaussian, PUP 3D-GS, and Hard Gaussian Splatting \cite{fan2024lightgaussian,fang2024minisplatting,hanson2025pup,kheradmand2024mcmc,xu2026hgs,zhang2024pixelgs}. Effective-rank analysis and geometry-oriented designs study Gaussian shape and spatial organization \cite{chen2024pgsr,hyung2024effective,yu2024gof}, while filtering and anchor-based representations change the relationship between stored primitives and primitives participating in camera-conditioned rendering \cite{lu2024scaffoldgs,ren2024octreegs,yu2024mipsplatting}. Feed-forward reconstructors can also predict Gaussian primitives directly from multiple images \cite{yi2024mvgamba}.

SplatAtlas compares the representations produced by different training methods across scenes. We study how variations in Gaussian count, opacity, scale, and axis ratio relate to methods and scenes, and whether method-specific configurations persist on held-out scenes. We then examine which regional allocation information methods share and which local differences remain within that common structure.

\subsection{Rendering Contributions and Representation Sensitivity}

Projection, opacity, and front-to-back compositing determine a Gaussian's contribution to an image. Mini-Splatting accumulates blending weights to assess primitive importance \cite{fang2024minisplatting}; LightGaussian and PUP use contribution or reconstruction sensitivity for pruning \cite{fan2024lightgaussian,hanson2025pup}. Sparse-view methods regularize training with random or uncertainty-guided Gaussian dropout \cite{xu2025dropoutgs,zhou2026fisher}, while co-adaptation analysis measures variation across different random subsets of a trained representation \cite{chen2025coadaptation}. These studies show that contributions and perturbations can be used to analyze and modify Gaussian representations. RAP predicts importance from primitive attributes and neighborhoods \cite{yang2026rap}. Oboe uses historical measurements to guide prediction on a new task \cite{yang2019oboe}.

SplatAtlas uses these measurements to study behavioral relationships across trained methods. We test whether historical deletion responses improve held-out-scene prediction beyond Gaussian count calibration, and how this advantage changes with deletion strength. For spatial allocation, we freeze region pairs with opposite count orders in the same scene and follow their changes through native projection and visibility weighting, examining whether disagreements in 3D allocation persist in rendering contributions.

\section{SplatAtlas: Benchmark and Reusable Research Resources}

\subsection{Benchmark Construction and Evaluation}

SplatAtlas compares 30 methods on nine Mip-NeRF 360 scenes \cite{barron2022mipnerf360}, twelve Tanks \& Temples scenes \cite{knapitsch2017tanks}, eight NeRF-Synthetic scenes \cite{mildenhall2020nerf}, and two Deep Blending scenes \cite{hedman2018deepblending}. All methods are trained using their official implementations and prescribed training configurations. We evaluate the final checkpoint after each method completes its full native training procedure, without early stopping or validation-based checkpoint selection. The corresponding run configurations and training records are retained in the released archives. Mip-NeRF 360, Tanks \& Temples, and Deep Blending scenes use SfM point initialization; NeRF-Synthetic (Blender) scenes use random point initialization. Images are downsampled by a factor of two for indoor Mip-NeRF 360 scenes, four for outdoor scenes, and two for Tanks \& Temples; NeRF-Synthetic and Deep Blending retain their original resolution. The method wrappers provide access to these implementations and link native checkpoints or exports to their corresponding renderers and retained execution configurations. This complete method--scene matrix supports both within-scene method comparisons and cross-scene study of a fixed method.

We compute PSNR, SSIM, and LPIPS-VGG on held-out render and reference images represented in RGB with 8 bits per channel \cite{wang2004ssim,zhang2018lpips}, covering 43,560 method--view evaluations over 1,452 held-out camera views. We also report native model storage and Gaussian count. Image evaluation covers all 30 methods. Analyses requiring persistent native 3D Gaussians use 27 of these methods; native attribute analysis uses 26 methods and 806 states. HoGS is excluded from attribute analysis because its native scales use a different coordinate convention. Nine states with low native Gaussian counts are additionally excluded from the disjoint-sample spatial protocol (\cref{tab:resource_support}).

\begin{table}[t]\centering\small\setlength{\tabcolsep}{3pt}
\caption{Benchmark and analysis coverage.}\label{tab:resource_support}
\begin{tabular}{@{}>{\raggedright\arraybackslash}p{0.59\columnwidth}rrr@{}}\toprule
Domain & Methods & Scenes & States\\\midrule
Shared image / asset benchmark & 30 & 31 & 930\\
Native-3D Gaussian counts / deletion responses & 27 & 31 & 837\\
Native attribute analysis & 26 & 31 & 806\\
Strict four-independent-sample spatial study & 27 & 31 & 828\\
16-view conditional ordering & 27 & 30 & 810\\\bottomrule
\end{tabular}

\end{table}

\begin{table*}[!t]\centering\footnotesize
\setlength{\tabcolsep}{1.8pt}
\renewcommand{\arraystretch}{1.25}
\caption{Comparison of Gaussian splatting resources.}
\label{tab:resource_landscape}
\begin{tabular}{@{}>{\raggedright\arraybackslash}p{76pt}>{\raggedright\arraybackslash}p{51pt}>{\raggedright\arraybackslash}p{56pt}cc>{\raggedright\arraybackslash}p{100pt}ccccc@{}}
\toprule
Resource & Venue & GS methods and scenes & \shortstack{Full\\matrix} & \shortstack{State\\access} & Assets & \shortstack{Native\\reload} & \shortstack{Interm.\\ckpts} & \shortstack{Train\\history} & \shortstack{Primitive\\records} & \shortstack{Fixed-state\\edits}\\
\midrule
NerfBaselines~\cite{kulhanek2024nerfbaselines} & NeurIPS 2025 & 15 GS folders & \(\times\) & \(\checkmark\) & Checkpoints and renders & \(\checkmark\) & \(\times\) & \(\checkmark\) & \(\times\) & \(\times\)\\
MUGSQA~\cite{chen2026mugsqa} & ICASSP 2026 & 5 methods, 55 objects & \(\times\) & \(\checkmark\) & Gaussian PLYs, videos, and scores & PLY & \(\times\) & \(\times\) & \(\times\) & \(\times\)\\
D3DGS Benchmark~\cite{wang2026robust} & Hugging Face & 4 \(\times\) 6 & \(\checkmark\) & \(\checkmark\) & PLY frames and cameras & PLY & \(\times\) & \(\times\) & \(\times\) & \(\times\)\\
Splatwizard~\cite{liu2025splatwizard} & CVPR Findings 2026 & 10 methods & \(\times\) & \(\times\) & Code and configs & \(\times\) & \(\times\) & \(\times\) & \(\times\) & \(\times\)\\
GSCodec Studio~\cite{li2025gscodec} & arXiv 2025 & Static and dynamic & \(\times\) & \(\times\) & Code and configs & \(\times\) & \(\times\) & \(\times\) & \(\times\) & \(\times\)\\
nvs-bench~\cite{nvsbench} & GitHub & 9 entries, 17 scenes & \(\times\) & \(\times\) & Code, renders, and metrics & \(\times\) & \(\times\) & \(\times\) & \(\times\) & \(\times\)\\
Renderer Benchmark~\cite{rendererbenchmark} & GitHub & 4 \(\times\) 11 & \(\checkmark\) & \(\times\) & Code and results & \(\times\) & \(\times\) & \(\times\) & \(\times\) & \(\checkmark\)\\
3DGS-IEval-15K~\cite{xing2025ieval} & ACM MM 2025 & 6 \(\times\) 10 & \(\checkmark\) & \(\times\) & Paper and project README & \(\times\) & \(\times\) & \(\times\) & \(\times\) & \(\times\)\\
GS-QA~\cite{martin2025gsqa} & QoMEX 2025 & 7 \(\times\) 8 & \(\checkmark\) & \(\times\) & Videos and scores & \(\times\) & \(\times\) & \(\times\) & \(\times\) & \(\times\)\\
3DGS-QA~\cite{wan2026perceptual} & AAAI 2026 & 1 pipeline, 15 objects & \(\times\) & \(\checkmark\) & Gaussian PLYs & PLY & \(\times\) & \(\times\) & \(\times\) & \(\checkmark\)\\
SceneSplat++~\cite{ma2025scenesplatpp} & NeurIPS 2025 & 1,060 eval. scenes & \(\times\) & \(\checkmark^{\mathrm{g}}\) & Gaussian scenes and benchmark code & \(\checkmark\) & \(\times\) & \(\times\) & \(\checkmark\) & \(\times\)\\
\midrule
\textbf{SplatAtlas} & This work & 30 \(\times\) 31 & \(\checkmark\) & \(\checkmark\) & Native checkpoints, Gaussian exports, training histories, run configurations, and measurement tables & \(\checkmark\) & \(\checkmark\) & \(\checkmark\) & \(\checkmark\) & \(\checkmark\)\\
\bottomrule
\end{tabular}
\vspace{2pt}\parbox{\textwidth}{\footnotesize Asset and record columns describe publicly available resources. Full matrix denotes complete accessible coverage of the listed method--scene or pipeline--scene/object matrix; a single pipeline can qualify. It is assessed independently of native state access. In the other availability columns, \(\checkmark\) denotes documented availability for at least part of the collection, and \(\times\) denotes no identified asset or record of that type. PLY denotes a renderable Gaussian export; native training-state restoration additionally requires the corresponding checkpoints and method-specific auxiliary weights. \textsuperscript{g} Access requires accepting the data terms.}
\end{table*}

\subsection{Retained Training Histories and Representations}

SplatAtlas retains training trajectories, intermediate checkpoints, final representations, saved native model assets, and run configurations linked to the renderers and cameras. Trajectory records track changes in Gaussian count, opacity, scale, and anisotropy statistics during optimization. Each saved checkpoint records its iteration, allowing researchers to follow an individual method's growth or compare saved training stages across methods. Intermediate models allow a particular training stage to be loaded and measured again; final native models support new renders and fixed-state experiments.

The method wrappers can restore these native states from the shareable run archives. SplatAtlas has been released on GitHub and Hugging Face; direct links are omitted in accordance with the conference's submission requirements.

Beyond the saved assets, SplatAtlas provides a registry-based execution framework for different Gaussian splatting methods. Each method enters through a wrapper around its native implementation. The wrapper preserves the method's own model, loss, optimizer, density-control rules, renderer, and dependencies, while exposing common operations for training, checkpointing, state restoration, camera rendering, logging, batched execution, and supported state queries. Shared entry points link training trajectories, saved stages, rendered outputs, and auxiliary buffers to the same method--scene state index.

A new method can enter the framework by registering its wrapper and run configuration, reusing common training, restoration, RGB rendering, image evaluation, result collection, and state management workflows. Measurements that depend on renderer-internal quantities or primitive-level edits require an additional native adapter. These adapters provide projected support and visible contribution or apply deletion masks before rerendering, while preserving each method's native projection, filtering, compositing, and primitive conventions.

\subsection{Reusable Measurements and Experimental Records}

Common measurements linked to each trained state include the native Gaussian count, Gaussian centers and their spatial allocation, image metrics, and supported physical or geometric summaries. Native adapters additionally provide projected support, visible contribution, and fixed-state intervention responses. Each measurement is linked to its state and the relevant region, camera, or operation, allowing existing records to be regrouped or a saved native state to be restored for new measurements. The analysis tables and run archives use the same state identifiers. As another representation study supported by this resource, Appendix~\ref{app:resourceG} shows that similar RGB scores can correspond to different foreground--background alpha coverage and examines its relationship to training backgrounds and further optimization of opacity and spherical harmonic (SH) coefficients.

\section{Method Characteristics and Behavior at Similar Image Quality}

\subsection{Similar Image Quality, Different Gaussian Configurations}

To examine how recent NVS improvements in Gaussian splatting appear under common evaluation, we first compare image quality across the 30 methods. Within the same scene, their NVS scores usually occupy a narrow range. The median cross-method PSNR interquartile range across 31 scenes is just 0.575\,dB, with 28 scenes below 1\,dB; SSIM and LPIPS-VGG score differences are also small (\cref{tab:photometric_iqr}).

\begin{table}[t]\centering\small\setlength{\tabcolsep}{3pt}
\caption{Median within-scene score spread (IQR). Each scene uses $Q_{75}-Q_{25}$ across 30 methods; rows report the median of these IQRs across scenes in each dataset. The final row uses all 31 scenes.}\label{tab:photometric_iqr}
\begin{tabular}{@{}lrrrr@{}}\toprule Dataset & Scenes & \shortstack{PSNR IQR\\(dB)} & \shortstack{SSIM\\IQR} & \shortstack{LPIPS\\IQR}\\\midrule
Mip-NeRF 360 & 9 & 0.490 & 0.0094 & 0.0212\\
Tanks \& Temples & 12 & 0.635 & 0.0163 & 0.0260\\
NeRF-Synthetic & 8 & 0.612 & 0.0023 & 0.0042\\
Deep Blending & 2 & 0.672 & 0.0129 & 0.0210\\
\midrule All scenes & 31 & 0.575 & 0.0113 & 0.0199\\
\bottomrule\end{tabular}\end{table}

As Gaussian splatting methods continue to evolve, many studies report NVS improvements over 3DGS or related baselines. These paper-by-paper comparisons demonstrate relative advantages within their respective experiments, but leave two questions without direct comparison: how the methods compare under common evaluation, and whether their reported advantages amount to an overall improvement over time. We therefore use 3DGS as a common reference to compare PSNR gains in the original papers and SplatAtlas, and summarize common-evaluation results by publication year (\cref{tab:publication_year}). Positive gains that are widespread in the original papers are concentrated in a few methods under common evaluation, while the overall PSNR level shows no clear upward shift across publication years. These results reveal a gap between within-paper relative advantages and overall quality improvement: frequent positive baseline comparisons do not correspond to equally widespread NVS advantages under common evaluation. Assessing the NVS progress brought by successive methods therefore requires placing paper-by-paper comparisons within a common cross-method evaluation.

\begin{table}[t]\centering\footnotesize
\setlength{\tabcolsep}{2.3pt}
\caption{Mip-NeRF 360 PSNR gains over 3DGS reported in the original papers and measured by SplatAtlas. Each count gives original papers / SplatAtlas.}\label{tab:publication_year}
\begin{tabular}{@{}lccccc@{}}\toprule
\shortstack{Publication\\year} & Methods & \shortstack{PSNR\\$>$3DGS} & \shortstack{Gain\\$>$0.1\,dB} & \shortstack{Gain\\$>$0.3\,dB} & \shortstack{SplatAtlas\\mean PSNR}\\\midrule
2024 & 17 & 13 / 4 & 12 / 2 & 5 / 1 & 27.32\\
2025--2026 & 12 & 6 / 2 & 5 / 1 & 3 / 0 & 27.28\\
\bottomrule\end{tabular}
\vspace{3pt}\parbox{\columnwidth}{\footnotesize Five methods use seven scenes. 3DGS-DR does not report Mip-NeRF 360 results; LapisGS and Octree-GS do not report PSNR. Gain counts compare each method with 3DGS on the same scene subset as its paper, while the SplatAtlas mean PSNR uses all nine scenes.}
\end{table}

Methods with close image scores still use different internal configurations. Among 5,995 native-3D method pairs whose PSNR differs by at most 0.6\,dB in the same scene, the scene-equal median absolute mean-opacity gap is 0.159, and the corresponding Gaussian count ratio is $1.72\times$. Scale and axis ratio also differ substantially (Appendix~\ref{app:attributes}). The Truck example makes this distinction concrete: similar image quality is achieved by Gaussian sets with markedly different counts, opacities, and shapes (\cref{fig:truck_native}).

\subsection{Representation Differences Have Cross-Scene Method Characteristics}

\begin{figure}[!t]\centering
\includegraphics[width=\columnwidth]{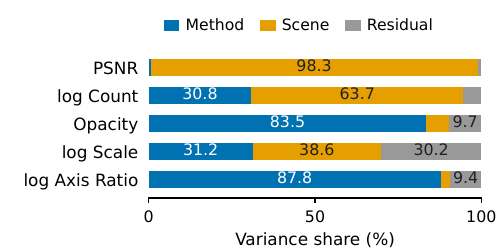}
\caption{Method, scene, and residual shares of variation. PSNR uses all 30 methods; native Gaussian attributes use 26 methods. Full values appear in Appendix~\ref{app:attributes}.}\label{fig:attributes}\label{fig:attribute_variance}\end{figure}

\begin{figure*}[!t]\centering
\includegraphics[width=\textwidth]{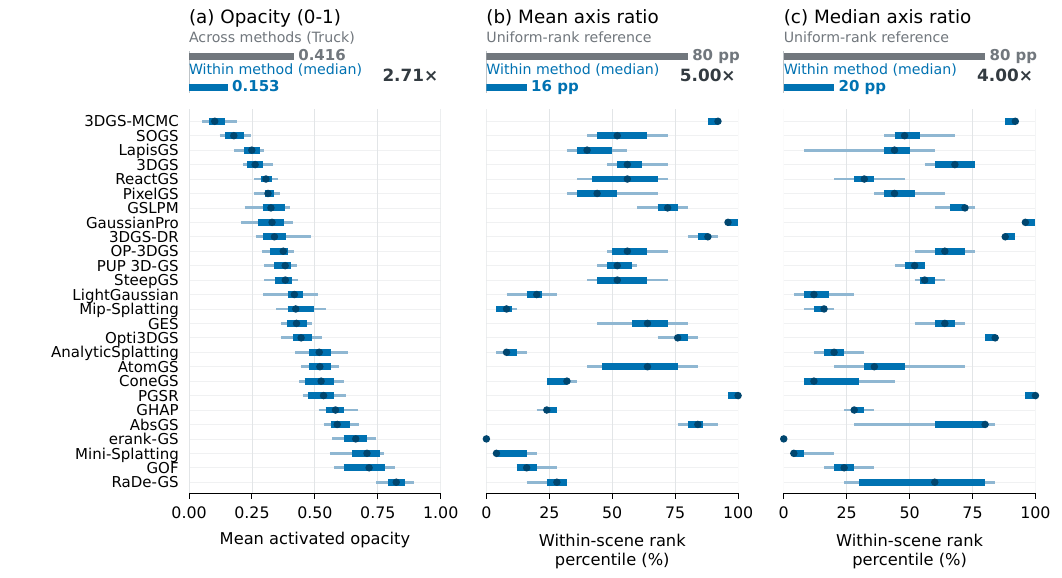}
\caption{Cross-scene distributions for 26 methods over 31 scenes. (a) Mean activated opacity. (b,c) Within-scene ranks of the arithmetic mean and per-Gaussian median axis ratio, with the same method order and 0--100\% rank scale. All panels follow opacity-median order. Top: zero-aligned 10th--90th percentile widths for across-method or uniform-rank references (gray) and median within-method variation (blue). Truck has the median scene spread. Below: method medians (dots), interquartile ranges (thick lines), and 10th--90th percentiles (thin lines).}\label{fig:attribute_distributions}\end{figure*}

Representation differences may vary with the scene or reflect configurations that methods repeatedly adopt. To distinguish these possibilities, we decompose the attribute matrices of 26 methods on 31 scenes into method, scene, and residual terms. PSNR variation is concentrated in the scene term, whereas the method terms account for 83.46\% of mean-opacity variation and 87.77\% of log mean-axis-ratio variation (\cref{fig:attributes}). Cross-scene distributions also show that low opacity or high within-scene axis-ratio rank recurs across scenes for some methods (\cref{fig:attribute_distributions}). These recurring attribute patterns show that the differences contain stable method characteristics.

We further examine whether the axis-ratio regularity persists under alternative state-level summaries. Replacing the arithmetic mean with the per-Gaussian median retains a leave-one-scene-out ranking correlation of 0.914, while increasing the method variance share from 87.77\% to 92.50\%. Averaging per-Gaussian log axis ratios gives a ranking correlation of 0.949 and a method variance share of 94.18\%. The method-specific ordering therefore persists across substantially different shape summaries (\cref{fig:attribute_distributions} and Appendix~\ref{app:attributes}).

\begin{figure*}[t]\centering
\includegraphics[width=0.94\textwidth]{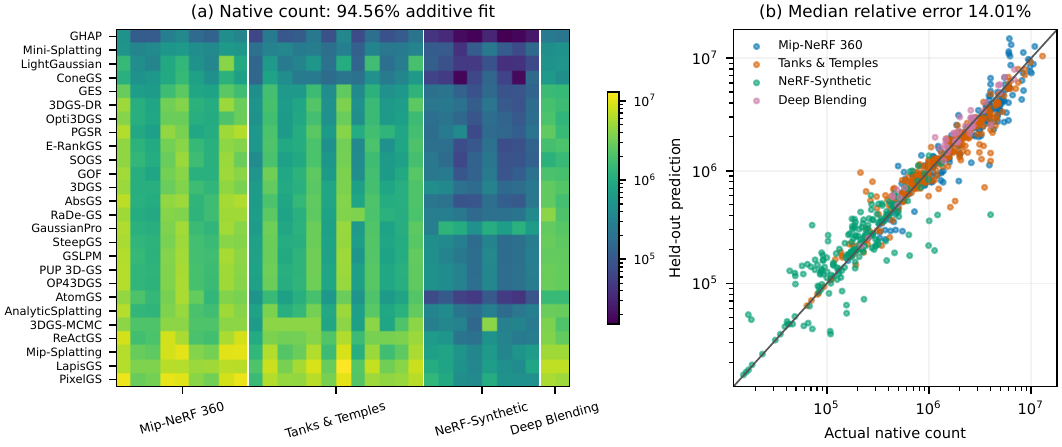}
\caption{Cross-scene regularities in Gaussian counts. (a) Native counts for the current attribute support of 26 methods on 31 scenes; method and scene terms explain 94.56\% of log-count variation. (b) Leave-one-scene-out predictions for 25 non-reference methods and 775 targets, using the measured 3DGS count in the target scene and method multipliers from the other 30 scenes; median relative error is 14.01\%.}\label{fig:resource2}\end{figure*}

We also test whether method characteristics can predict attributes in scenes excluded from their estimation. For each target method, we estimate its typical difference or multiplier relative to 3DGS on other scenes, then combine it with the measured 3DGS attribute in the held-out scene. For mean opacity, the median relative error is 8.58\%, and the median within-scene Spearman correlation between predicted and measured method rankings is 0.947 (\cref{tab:attribute_prediction}). The method's own historical opacity median also provides a good prediction, indicating that its numerical level remains relatively stable as scenes change.

\begin{table}[t]\centering\small\setlength{\tabcolsep}{3.5pt}
\caption{Leave-one-scene-out attribute prediction for 26 methods. Errors are median relative errors (percent) over 775 non-reference targets; rank is the median within-scene Spearman correlation.}\label{tab:attribute_prediction}
\begin{tabular}{@{}lrrrr@{}}\toprule
Attribute & Method & 3DGS & History & Rank\\\midrule
Count & 14.01 & 35.59 & 63.04 & 0.897\\
Opacity & 8.58 & 42.49 & 9.78 & 0.947\\
Scale & 9.68 & 17.58 & 31.27 & 0.802\\
Axis ratio & 68.52 & 100.00 & 73.77 & 0.948\\
\bottomrule\end{tabular}\end{table}

Gaussian count has a larger scene term, so its cross-scene regularity appears mainly in relative multipliers. Using the same-scene 3DGS count as a reference, method-multiplier prediction has a leave-one-scene-out median relative error of 14.01\%, substantially below prediction from historical absolute counts. Native scale likewise benefits from a scene reference; count and scale thus have stable relative configurations, whereas opacity retains relatively stable numerical levels and axis ratio mainly preserves relatively stable method rankings. These distinct, method-specific representation characteristics persist across scenes. NVS quality is dominated by scene variation, while the training method largely determines opacity and Gaussian shape, and these opacity and shape differences remain recognizable on held-out scenes.

\subsection{Method Characteristics Extend to Deletion Responses}

Predictable attributes show that methods repeatedly form certain configurations. To test whether these characteristics also appear in the image changes caused by editing a representation, we randomly delete some Gaussians while keeping the remaining parameters and rendering conditions fixed, and measure the mean squared change in floating-point RGB before and after deletion. For cross-scene prediction, small-fraction deletion responses from other methods first estimate the response scale of the held-out scene. The target method's relative responses on historical scenes then predict its response to a larger deletion fraction. Count calibration (N-current) uses the same scene scale and a count--response relationship shared across methods.

Historical responses contain information beyond Gaussian counts that can be used across scenes to predict image changes after larger deletions in a new scene, extending configuration regularities to behavior after modification. When 0.1\% deletion responses predict 1\% deletion, prediction error is about 8.5\% lower than count calibration in both random splits. Increasing the input deletion fraction to 1\% extends this advantage to stronger modifications: for 5\% deletion, errors fall by 10.36\% and 7.93\% in the two splits.

The predictive advantage changes with modification strength. With the input fixed at 0.1\%, the advantage of historical responses over count calibration gradually weakens as the target deletion fraction grows and becomes a disadvantage at 10\%. A 1\% input strengthens prediction of the 2.5\% and 5\% targets, but the error reduction at 10\% also shrinks to about 1--2\%. Direct measurements further show that, as deletion increases from 2.5\% to 10\%, RGB response per unit removed fraction increases by a median 22.5\% in paired comparisons of the same state and seed. Thus, responses measured at lower strength help predict stronger modifications, but their advantage over count calibration diminishes as target strength increases further.

\section{From Spatial Allocation Differences to Common Rendering Contributions}

Section~4 shows that methods retain their own configuration and modification-response characteristics behind similar NVS scores. We now examine what these configurations share in unmodified rendering. Overall attributes do not describe how Gaussians act within a scene; we therefore examine regional allocation and follow its contribution relationships through projection and visibility weighting.

\begin{figure*}[t]\centering
\includegraphics[width=\textwidth]{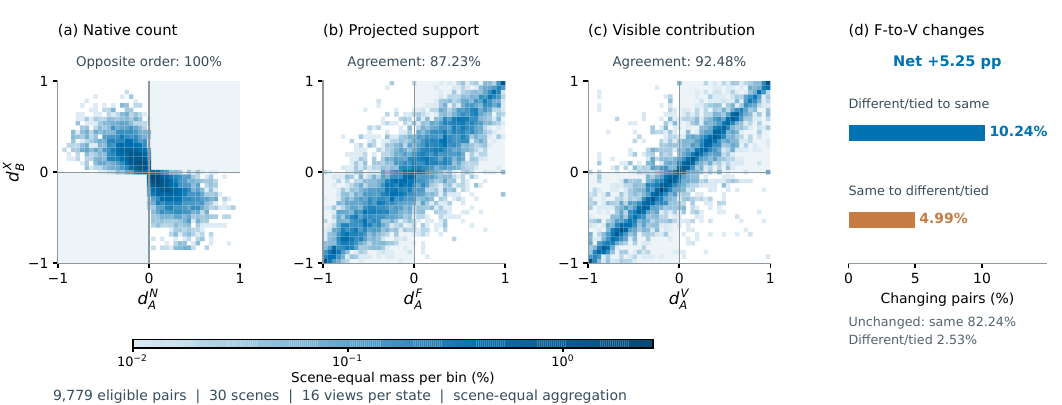}
\caption{From spatial disagreement to rendering agreement. All 9,779 eligible method pairs are compared on their fixed region pairs. Coordinates are normalized regional differences, $d_m^X=(X_{m,R_1}-X_{m,R_2})/(X_{m,R_1}+X_{m,R_2})$, with zero totals placed at zero. Density and transition percentages weight the 30 scenes equally. (a) Native count orders are opposite by selection. (b,c) Projected support and visible contribution frequently give the same nonzero order. (d) Bars show transitions to and from the same order; unchanged shares are listed below. The net gain is 5.25 percentage points.}\label{fig:allocation_contribution}\label{fig:resource3}\label{fig:resource4}\end{figure*}

\subsection{Local Differences Within Shared Allocation Structure}

We first test whether Gaussian sets with different total counts and attributes still share spatial allocation structure. To distinguish shared occupancy from shared allocation proportions, we use one method's regional Gaussian shares to predict independent samples from another method and compare the predictions against a fine-grid occupancy baseline. Regional shares provide additional information in all 31 scenes, with a scene-equal mean gain of 0.721 bit per target point. Methods therefore share information about how Gaussians are distributed among regions, beyond which locations are occupied.

Isotonic calibration does not remove all cross-method differences in regional shares. After calibration, the cross-method regional residual remains at 6.05 percentage points. Between independent samples of the same state, the residual is 0.405 percentage points, or 0.507 when taking absolute residuals per state. The cross-method residual is nearly twelve times this same-state absolute-residual reference, revealing substantial local allocation differences beyond sampling variation (Appendix~\ref{app:resourceC}). Pairs with similar Gaussian counts or PSNR also retain both shared information and local differences. One method therefore provides information about another method's allocation without recovering its particular shares: within-scene spatial allocation contains both cross-method relationships and persistent local distinctions.

\subsection{Count Disagreements Become Common Contribution Orders in Rendering}

We next examine whether local share differences change the imaging-contribution relationships between regions. Gaussian counts weight primitives equally, while rendering also depends on projected footprints, opacity, and occlusion. We therefore select cases where two methods give opposite count orders to the same region pair. On fixed regions and cameras, we compare native count $N$, projected support $F$, and visible contribution $V$ in sequence. $F$ accumulates pixel support accepted by native footprints, while $V$ accumulates blending weights determined by opacity and forward transmittance. Starting from explicitly opposite Gaussian count orders makes it possible to observe whether this disagreement between the two methods persists through the rendering process.

Across 9,779 eligible method pairs in 30 scenes, scene-equal order agreement reaches 87.23\% for projected support and 92.48\% for visible contribution (\cref{fig:allocation_contribution}). Common regional orders already emerge frequently at the projected-support stage, and visibility weighting adds another 5.25 percentage points. Different Gaussian configurations can therefore produce common rendering behavior: even when two methods assign opposite Gaussian count orders to the same two spatial regions, native projection and visibility weighting frequently yield the same rendering-contribution order for those regions.

\section{Conclusion}

We build SplatAtlas, evaluating 30 Gaussian splatting methods on 31 common scenes and linking 930 training results to training trajectories, intermediate checkpoints, and recoverable native states. This resource enables direct comparison and analysis of representation organization and rendering behavior across methods.

We find that methods achieve similar NVS quality while forming Gaussian representations with stable method characteristics. Image scores are mainly affected by scenes, whereas opacity and axis ratio show strong method dependence. Gaussian count, scale, and other attributes exhibit different forms of cross-scene regularity. Methods also share spatial allocation structure while retaining substantial local differences in that spatial allocation, and opposite Gaussian count orders often become consistent rendering-contribution orders through projection and visibility weighting. Method-specific deletion responses help predict image changes on new scenes; the advantage of these responses over shared count calibration varies with deletion strength.

These results show that important differences between Gaussian splatting methods appear not only in final image quality, but also in representation configurations and rendering behavior that exhibit cross-scene regularities. SplatAtlas provides a reusable state-level experimental foundation for studying these differences between Gaussian splatting methods, extending method comparison from image scores to representation organization and the behavior of those representations.\par

\nobalance
\section*{LLM Usage Statement}
GPT (OpenAI) was used to assist with related-work literature searches, figure-generation code, and software environment setup. The authors take responsibility for the final content and reported results.

{\small\linespread{0.96}\selectfont\setlength{\bibsep}{0.2pt plus 0.4pt}\bibliographystyle{ieeenat_fullname}\bibliography{refs_current}}
\appendix\onecolumn
\setlength{\LTpre}{4pt plus 2pt minus 1pt}
\setlength{\LTpost}{4pt plus 2pt minus 1pt}
\section{Full Benchmark and Reusable Assets}\label{app:resourceA}

\subsection{Panel, image evaluation, and stored weights}
Dataset means average views within each scene and then weight scenes equally. Image measurements use RGB8 PSNR, SSIM, and LPIPS with the VGG backbone. Native asset size includes checkpoint weights and required auxiliary weights. The image and raster benchmark includes 2DGS surfels and the camera-conditioned Gaussian sets generated by Scaffold-GS and Octree-GS.

{\footnotesize\setlength{\tabcolsep}{2.7pt}\renewcommand{\arraystretch}{1.12}
\begin{longtable}{@{}lrrrrrrrrrrrrr@{}}
\caption{Complete 30-method benchmark. Each dataset block is PSNR / SSIM / LPIPS-VGG. Weight size is the 31-scene mean selected native asset size in decimal MB.}\\
\toprule Method & \multicolumn{3}{c}{Mip-NeRF 360} & \multicolumn{3}{c}{Tanks \& Temples} & \multicolumn{3}{c}{NeRF-Synthetic} & \multicolumn{3}{c}{Deep Blending} & MB\\
\cmidrule(lr){2-4}\cmidrule(lr){5-7}\cmidrule(lr){8-10}\cmidrule(lr){11-13}
 & PSNR & SSIM & LPIPS & PSNR & SSIM & LPIPS & PSNR & SSIM & LPIPS & PSNR & SSIM & LPIPS & \\\midrule\endfirsthead
\toprule Method & \multicolumn{3}{c}{Mip-NeRF 360} & \multicolumn{3}{c}{Tanks \& Temples} & \multicolumn{3}{c}{NeRF-Synthetic} & \multicolumn{3}{c}{Deep Blending} & MB\\
\cmidrule(lr){2-4}\cmidrule(lr){5-7}\cmidrule(lr){8-10}\cmidrule(lr){11-13}
 & PSNR & SSIM & LPIPS & PSNR & SSIM & LPIPS & PSNR & SSIM & LPIPS & PSNR & SSIM & LPIPS & \\\midrule\endhead
2DGS~\cite{huang20242dgs} & 27.38 & 0.807 & 0.266 & 22.99 & 0.813 & 0.257 & 35.14 & 0.975 & 0.035 & 27.09 & 0.817 & 0.360 & 456.8\\
3DGS~\cite{kerbl2023gs} & 27.56 & 0.815 & 0.258 & 23.54 & 0.826 & 0.236 & 35.31 & 0.976 & 0.035 & 27.31 & 0.824 & 0.345 & 385.5\\
3DGS-DR~\cite{ye20243dgsdr} & 26.59 & 0.788 & 0.303 & 21.79 & 0.776 & 0.319 & 34.57 & 0.972 & 0.040 & 25.98 & 0.811 & 0.392 & 350.1\\
3DGS-MCMC~\cite{kheradmand2024mcmc} & 27.90 & 0.832 & 0.229 & 23.65 & 0.832 & 0.228 & 35.15 & 0.976 & 0.036 & 27.13 & 0.818 & 0.354 & 578.1\\
AbsGS~\cite{ye2024absgs} & 27.28 & 0.814 & 0.231 & 23.08 & 0.814 & 0.238 & 35.17 & 0.976 & 0.033 & 27.07 & 0.809 & 0.357 & 444.3\\
AnalyticSplatting~\cite{liang2024analyticsplatting} & 27.56 & 0.815 & 0.259 & 23.38 & 0.822 & 0.246 & 35.17 & 0.975 & 0.036 & 27.11 & 0.820 & 0.354 & 481.8\\
AtomGS~\cite{liu2024atomgs} & 27.41 & 0.814 & 0.255 & 23.52 & 0.813 & 0.264 & 33.69 & 0.967 & 0.049 & 26.99 & 0.819 & 0.363 & 364.8\\
ConeGS~\cite{baranowski2025conegs} & 27.69 & 0.823 & 0.242 & 22.49 & 0.796 & 0.274 & 34.71 & 0.975 & 0.035 & 27.80 & 0.828 & 0.343 & 104.1\\
erank-GS~\cite{hyung2024effective} & 26.40 & 0.801 & 0.262 & 21.08 & 0.766 & 0.317 & 34.69 & 0.974 & 0.036 & 25.77 & 0.809 & 0.389 & 350.1\\
GaussianPro~\cite{cheng2024gaussianpro} & 27.46 & 0.811 & 0.262 & 23.27 & 0.816 & 0.254 & 34.88 & 0.976 & 0.032 & 26.87 & 0.815 & 0.362 & 479.3\\
GES~\cite{hamdi2024ges} & 27.01 & 0.793 & 0.296 & 23.23 & 0.817 & 0.258 & 34.61 & 0.973 & 0.039 & 27.28 & 0.824 & 0.354 & 232.1\\
GHAP~\cite{wang2025ghap} & 26.51 & 0.765 & 0.361 & 23.20 & 0.798 & 0.303 & 33.37 & 0.965 & 0.054 & 27.39 & 0.828 & 0.365 & 39.1\\
GOF~\cite{yu2024gof} & 27.18 & 0.820 & 0.242 & 22.74 & 0.809 & 0.263 & 34.80 & 0.974 & 0.036 & 27.02 & 0.818 & 0.355 & 388.7\\
GSLPM~\cite{yang2024gslpm} & 27.57 & 0.819 & 0.257 & 23.41 & 0.820 & 0.251 & 35.21 & 0.976 & 0.034 & 27.09 & 0.820 & 0.355 & 466.0\\
HoGS~\cite{liu2025hogs} & 27.12 & 0.811 & 0.260 & 22.78 & 0.801 & 0.275 & 34.72 & 0.974 & 0.037 & 26.39 & 0.815 & 0.389 & 1114.2\\
LapisGS~\cite{shi2024lapisgs} & 27.05 & 0.811 & 0.251 & 22.81 & 0.823 & 0.218 & 35.28 & 0.977 & 0.031 & 24.31 & 0.767 & 0.411 & 1057.5\\
LightGaussian~\cite{fan2024lightgaussian} & 27.03 & 0.798 & 0.294 & 22.21 & 0.780 & 0.322 & 33.43 & 0.968 & 0.048 & 25.12 & 0.801 & 0.405 & 148.3\\
Mini-Splatting~\cite{fang2024minisplatting} & 27.30 & 0.821 & 0.260 & 22.66 & 0.808 & 0.274 & 34.47 & 0.974 & 0.036 & 27.55 & 0.829 & 0.356 & 73.2\\
Mip-Splatting~\cite{yu2024mipsplatting} & 27.66 & 0.826 & 0.223 & 22.74 & 0.813 & 0.243 & 35.60 & 0.977 & 0.032 & 26.26 & 0.800 & 0.370 & 917.2\\
Octree-GS~\cite{ren2024octreegs} & 27.53 & 0.815 & 0.258 & 23.80 & 0.818 & 0.252 & 35.35 & 0.974 & 0.038 & 27.86 & 0.829 & 0.353 & 76.2\\
OP43DGS~\cite{huang2024optimal} & 27.45 & 0.815 & 0.257 & 23.08 & 0.817 & 0.252 & 35.16 & 0.975 & 0.035 & 27.04 & 0.817 & 0.355 & 471.5\\
Opti3DGS~\cite{farooq2025opti3dgs} & 27.40 & 0.815 & 0.262 & 23.39 & 0.820 & 0.249 & 35.11 & 0.975 & 0.035 & 27.41 & 0.824 & 0.347 & 286.9\\
PGSR~\cite{chen2024pgsr} & 26.89 & 0.814 & 0.265 & 22.43 & 0.801 & 0.272 & 33.56 & 0.971 & 0.041 & 27.06 & 0.813 & 0.370 & 404.9\\
PixelGS~\cite{zhang2024pixelgs} & 27.59 & 0.825 & 0.222 & 23.27 & 0.822 & 0.230 & 35.49 & 0.977 & 0.032 & 26.37 & 0.804 & 0.368 & 1079.8\\
PUP 3D-GS~\cite{hanson2025pup} & 27.51 & 0.815 & 0.256 & 23.27 & 0.820 & 0.248 & 35.18 & 0.975 & 0.035 & 26.97 & 0.818 & 0.356 & 474.5\\
RaDe-GS~\cite{zhang2024radegs} & 27.10 & 0.822 & 0.252 & 22.44 & 0.823 & 0.232 & 33.78 & 0.972 & 0.040 & 27.59 & 0.830 & 0.331 & 455.7\\
ReactGS~\cite{cheng2025reactgs} & 27.52 & 0.824 & 0.226 & 22.80 & 0.811 & 0.246 & 35.38 & 0.976 & 0.034 & 26.00 & 0.802 & 0.377 & 722.1\\
Scaffold-GS~\cite{lu2024scaffoldgs} & 27.70 & 0.815 & 0.263 & 23.80 & 0.827 & 0.244 & 35.23 & 0.975 & 0.038 & 27.97 & 0.832 & 0.340 & 93.8\\
SOGS~\cite{morgenstern2024sogs} & 27.52 & 0.816 & 0.252 & 23.28 & 0.818 & 0.249 & 34.67 & 0.973 & 0.038 & 27.51 & 0.828 & 0.349 & 339.5\\
SteepGS~\cite{wang2025steepgs} & 27.41 & 0.809 & 0.262 & 23.25 & 0.817 & 0.251 & 35.15 & 0.975 & 0.035 & 27.04 & 0.818 & 0.357 & 439.0\\
\bottomrule\end{longtable}}

{\scriptsize\setlength{\tabcolsep}{3pt}
\begin{longtable}{@{}llrrrrr@{}}
\caption{Per-scene coverage, median PSNR, and cross-method interquartile ranges for all three image metrics across 30 methods.}\\
\toprule Dataset & Scene & States & Median PSNR & PSNR IQR & SSIM IQR & LPIPS IQR\\\midrule\endfirsthead
\toprule Dataset & Scene & States & Median PSNR & PSNR IQR & SSIM IQR & LPIPS IQR\\\midrule\endhead
Mip-NeRF 360 & bicycle & 30 & 25.246 & 0.258 & 0.0202 & 0.0383\\
Mip-NeRF 360 & bonsai & 30 & 32.119 & 0.690 & 0.0063 & 0.0148\\
Mip-NeRF 360 & counter & 30 & 28.948 & 0.490 & 0.0094 & 0.0123\\
Mip-NeRF 360 & flowers & 30 & 21.554 & 0.280 & 0.0277 & 0.0319\\
Mip-NeRF 360 & garden & 30 & 27.312 & 0.489 & 0.0087 & 0.0149\\
Mip-NeRF 360 & kitchen & 30 & 31.173 & 0.715 & 0.0080 & 0.0134\\
Mip-NeRF 360 & room & 30 & 31.383 & 0.845 & 0.0092 & 0.0212\\
Mip-NeRF 360 & stump & 30 & 26.592 & 0.481 & 0.0211 & 0.0254\\
Mip-NeRF 360 & treehill & 30 & 22.493 & 0.513 & 0.0130 & 0.0396\\
Tanks \& Temples & auditorium & 30 & 24.100 & 0.617 & 0.0113 & 0.0233\\
Tanks \& Temples & ballroom & 30 & 24.053 & 0.670 & 0.0161 & 0.0177\\
Tanks \& Temples & barn & 30 & 27.819 & 0.509 & 0.0127 & 0.0211\\
Tanks \& Temples & caterpillar & 30 & 23.402 & 0.558 & 0.0207 & 0.0307\\
Tanks \& Temples & courtroom & 30 & 22.990 & 0.725 & 0.0190 & 0.0300\\
Tanks \& Temples & lighthouse & 30 & 22.313 & 0.943 & 0.0138 & 0.0260\\
Tanks \& Temples & museum & 30 & 21.150 & 0.652 & 0.0188 & 0.0195\\
Tanks \& Temples & palace & 30 & 19.603 & 0.977 & 0.0192 & 0.0452\\
Tanks \& Temples & playground & 30 & 25.781 & 0.489 & 0.0127 & 0.0199\\
Tanks \& Temples & temple & 30 & 20.620 & 1.154 & 0.0300 & 0.0372\\
Tanks \& Temples & train & 30 & 21.560 & 0.408 & 0.0165 & 0.0346\\
Tanks \& Temples & truck & 30 & 24.466 & 0.283 & 0.0070 & 0.0261\\
NeRF-Synthetic & chair & 30 & 36.315 & 0.793 & 0.0021 & 0.0032\\
NeRF-Synthetic & drums & 30 & 27.150 & 0.303 & 0.0026 & 0.0032\\
NeRF-Synthetic & ficus & 30 & 37.066 & 0.649 & 0.0018 & 0.0023\\
NeRF-Synthetic & hotdog & 30 & 38.815 & 0.556 & 0.0021 & 0.0054\\
NeRF-Synthetic & lego & 30 & 38.408 & 1.160 & 0.0039 & 0.0052\\
NeRF-Synthetic & materials & 30 & 31.941 & 0.575 & 0.0045 & 0.0059\\
NeRF-Synthetic & mic & 30 & 37.471 & 1.120 & 0.0015 & 0.0012\\
NeRF-Synthetic & ship & 30 & 33.169 & 0.454 & 0.0044 & 0.0071\\
Deep Blending & drjohnson & 30 & 24.235 & 0.771 & 0.0208 & 0.0309\\
Deep Blending & playroom & 30 & 29.899 & 0.573 & 0.0051 & 0.0111\\
\bottomrule\end{longtable}}

\subsection{Reusable state and analysis interfaces}
The execution framework connects native methods to shared operations and retains the resulting state records and measurements.

{\small\setlength{\tabcolsep}{4pt}
\begin{center}
\begin{tabular}{@{}>{\raggedright\arraybackslash}p{.20\linewidth}>{\raggedright\arraybackslash}p{.38\linewidth}>{\raggedright\arraybackslash}p{.36\linewidth}@{}}
\toprule
Layer & Shared SplatAtlas capability & Method-specific responsibility\\\midrule
Registration and loading & Resolves the run configuration to a registered wrapper & Native model code, dependencies, and asset formats\\
Training and execution & Training dispatch, logging, checkpointing, restoration, offline rendering, and batched runs & Losses, optimizers, density control, pruning, and update rules\\
State records & Links trajectories, saved stages, cameras, rendered outputs, auxiliary buffers, and terminal states & Auxiliary networks, anchors, embeddings, and other native assets\\
Common evaluation & RGB metrics and supported spatial, physical, surface, or geometric queries & Centers, Gaussian counts, fields, and representation-specific outputs\\
Native measurement adapters & Organizes cameras, interventions, and measurement records & Renderer buffers for projected support and visible contribution, and primitive-level deletion\\
Result access & State index, compact analysis tables, archive links, and website export & ---\\
\bottomrule
\end{tabular}
\end{center}}

A method wrapper implements native initialization, a training step, save and restore operations, camera rendering, and the queries supported by its representation. A method can then use the shared execution and evaluation pipeline. Renderer-internal measurements and primitive edits use a separate adapter when their semantics differ from the standard Gaussian path. Selected native before/after renders and deletion masks illustrate the intervention records. Execution configurations are retained alongside saved states.
\subsection{Access and Reuse}
We have released several terabytes of SplatAtlas data on Hugging Face. The release includes the 930 retained method--scene training states, native model assets and auxiliary weights, training trajectories, intermediate checkpoints, run configurations, cameras, rendering records, and measurement tables. A shared state index links these assets to their corresponding methods, scenes, and training stages. Together with the method wrappers and native measurement adapters, these resources allow researchers to restore saved states, reproduce rendering measurements, and conduct new representation and fixed-state intervention studies.

\subsection{Extended resource comparison}
Table~\ref{tab:resource_landscape_extended} extends the resource comparison. The state columns record whether a resource generates trained representations and how those states can be accessed. Subset indicates a partial release or examples. Full matrix denotes complete accessible coverage of the listed method--scene or pipeline--scene/object matrix, including a single pipeline, independently of native state access, based on publicly accessible assets.

{\small\setlength{\tabcolsep}{2pt}
\begin{longtable}{@{}>{\raggedright\arraybackslash}p{110pt}>{\raggedright\arraybackslash}p{105pt}ccc>{\raggedright\arraybackslash}p{159pt}@{}}
\caption{Extended comparison of Gaussian splatting resources.}\label{tab:resource_landscape_extended}\\
\toprule Resource & GS coverage & Full matrix & \shortstack{States\\generated} & \shortstack{State\\access} & Assets\\\midrule\endfirsthead
\toprule Resource & GS coverage & Full matrix & \shortstack{States\\generated} & \shortstack{State\\access} & Assets\\\midrule\endhead
\bottomrule\endlastfoot
\multicolumn{6}{@{}l}{\textbf{Multi-method state archives}}\\
NerfBaselines~\cite{kulhanek2024nerfbaselines} & 15 GS folders & \(\times\) & \(\checkmark\) & \(\checkmark\) & Checkpoints and renders\\
MUGSQA~\cite{chen2026mugsqa} & 5 methods, 55 objects & \(\times\) & \(\checkmark\) & \(\checkmark\) & Gaussian PLYs, videos, and scores\\
D3DGS Benchmark~\cite{wang2026robust} & 4 \(\times\) 6 & \(\checkmark\) & \(\checkmark\) & \(\checkmark\) & PLY frames and cameras\\
\addlinespace
\multicolumn{6}{@{}l}{\textbf{Benchmark software and result collections}}\\
Splatwizard~\cite{liu2025splatwizard} & 10 methods & \(\times\) & \(\checkmark\) & \(\times\) & Code and configs\\
GSCodec Studio~\cite{li2025gscodec} & Static and dynamic & \(\times\) & \(\checkmark\) & \(\times\) & Code and configs\\
nvs-bench~\cite{nvsbench} & 9 entries, 17 scenes & \(\times\) & \(\checkmark\) & \(\times\) & Code, renders, and metrics\\
Renderer Benchmark~\cite{rendererbenchmark} & 4 \(\times\) 11 & \(\checkmark\) & \(\checkmark\) & \(\times\) & Code and results\\
CVISS GS Benchmark~\cite{cviss2025gsbenchmark} & 10 listed scenes & \(\times\) & \(\checkmark\) & \(\times\) & Web metrics and visual examples\\
3DGS.zip~\cite{bagdasarian2025gszip} & Compression survey & \(\times\) & \(\times\) & \(\times\) & Collected literature results\\
\addlinespace
\multicolumn{6}{@{}l}{\textbf{Quality assessment and compression databases}}\\
3DGS-IEval-15K~\cite{xing2025ieval} & 6 \(\times\) 10 & \(\checkmark\) & \(\checkmark\) & \(\times\) & Paper and project README\\
GS-QA~\cite{martin2025gsqa} & 7 \(\times\) 8 & \(\checkmark\) & \(\checkmark\) & \(\times\) & Videos and scores\\
GSQA / GGSC~\cite{yang2024ggsc} & 1 codec, 15 scenes & \(\times\) & \(\checkmark\) & Subset & Example reconstructed PLY\\
3DGSI-Assessor / IEval-15K+~\cite{xing2026gsiassessor} & 6 methods, 10 scenes & \(\times\) & \(\checkmark\) & \(\times\) & Paper\\
3DGS-VBench~\cite{xing2025vbench} & 6 methods, 11 scenes & \(\times\) & \(\checkmark\) & \(\times\) & Paper\\
3DGS-VBench+ / 3DGSV-Assessor~\cite{xing2026vbenchplus} & 6 methods, 33 scenes & \(\times\) & \(\checkmark\) & \(\times\) & Paper\\
GScomp-QA~\cite{martin2026gscompqa} & 13 scenes & \(\times\) & \(\checkmark\) & \(\times\) & Videos and scores\\
\addlinespace
\multicolumn{6}{@{}l}{\textbf{Gaussian corpora and earlier representation releases}}\\
Original 3DGS~\cite{kerbl2023gs} & 1 \(\times\) 21 & \(\checkmark\) & \(\checkmark\) & \(\checkmark\) & Pretrained weights and evaluation images\\
DL3DV-GS-960P~\cite{chen2025fcgs} & 1 pipeline, 6,939 scenes & \(\checkmark\) & \(\checkmark\) & \(\checkmark\) & Pretrained 3DGS with checkpoint files\\
SceneSplat++~\cite{ma2025scenesplatpp} & 1,060 eval. scenes & \(\times\) & \(\checkmark\) & \(\checkmark^{\mathrm{g}}\) & Gaussian scenes and benchmark code\\
3DGS-QA~\cite{wan2026perceptual} & 1 pipeline, 15 objects & \(\times\) & \(\checkmark\) & \(\checkmark\) & Gaussian PLYs\\
GausPcc-1K~\cite{wang2025gauspcc} & 1,000 Gaussian clouds & \(\times\) & \(\checkmark\) & Subset & Gaussian point-cloud dataset and codec weights\\
\addlinespace
\midrule
\textbf{SplatAtlas} & 30 \(\times\) 31 & \(\checkmark\) & \(\checkmark\) & \(\checkmark\) & Native checkpoints, Gaussian exports, training histories, run configurations, and measurement tables\\
\end{longtable}}

\section{Gaussian Counts: Protocols and Complete Summaries}\label{app:resourceB}

\subsection{Native and raster-input Gaussian counts}
The native Gaussian count measures the persistent Gaussian rows in the terminal export (837 states). For the affected PGSR exports, the loader removes rows with nonfinite stored parameters or activated centers, opacities, or scales after loading and before measurement. The raster-input Gaussian count measures the \texttt{means3D} rows passed to the native rasterizer, after any wrapper-side selection and camera-conditioned expansion but before rasterizer-internal culling or filtering. We take the arithmetic mean of the per-view counts over the two or eight protocol cameras for each of the 930 states.

The additive log-count fit has method and scene effects and is evaluated by $1-\mathrm{SSE}/\mathrm{TSS}$ on the corresponding measured matrix. It is a descriptive fit. Prediction excludes the target scene, or the target dataset for held-dataset prediction. The method multiplier is the median training-scene log ratio to vanilla 3DGS and takes the target scene's measured vanilla count as its reference. The reference method itself is excluded from prediction targets, leaving 806 native and 899 raster targets.

Family Multiplier groups methods by native representation: native2D contains 2DGS, anchor contains Scaffold-GS and Octree-GS, and native3D contains the other 27 methods. For raster-input counts $N_{m,t}$ and training scenes $T$, let $\beta_{m,T}=\operatorname{median}_{t\in T}(\log N_{m,t}-\log N_{0,t})$, with vanilla 3DGS indexed by $0$. For the family $\mathcal F(m)$ containing method $m$, the prediction is $\widehat N_{m,s}=N_{0,s}\exp[\operatorname{median}_{j\in\mathcal F(m)}\beta_{j,T}]$.

{\footnotesize\setlength{\tabcolsep}{3pt}
\begin{longtable}{@{}lllrrrl@{}}
\caption{Gaussian count prediction. Record median and scene-equal mean relative errors have different aggregation; intervals refer to the scene-equal mean. All values are percentages.}\\
\toprule Count domain & Holdout & Rule & Targets & Median & Scene mean & Scene interval\\\midrule\endfirsthead
\toprule Count domain & Holdout & Rule & Targets & Median & Scene mean & Scene interval\\\midrule\endhead
native & LOSO & Method Multiplier & 806 & 14.27 & 23.63 & [20.04, 27.80]\\
native & LOSO & Method Absolute Median & 806 & 63.59 & 193.44 & [109.84, 289.31]\\
native & LOSO & Global Multiplier & 806 & 34.17 & 103.48 & [96.00, 112.07]\\
native & LODO & Method Multiplier & 806 & 15.31 & 26.43 & [22.37, 31.11]\\
native & LODO & Method Absolute Median & 806 & 69.13 & 282.45 & [149.75, 431.65]\\
native & LODO & Global Multiplier & 806 & 34.49 & 104.87 & [96.99, 113.92]\\
raster & LOSO & Method Multiplier & 899 & 14.76 & 31.80 & [25.73, 38.62]\\
raster & LOSO & Method Absolute Median & 899 & 63.47 & 188.07 & [109.09, 278.73]\\
raster & LOSO & Global Multiplier & 899 & 36.26 & 135.34 & [112.85, 162.40]\\
raster & LOSO & Family Multiplier & 899 & 32.94 & 103.74 & [93.40, 115.18]\\
raster & LODO & Method Multiplier & 899 & 16.55 & 34.66 & [28.52, 41.33]\\
raster & LODO & Method Absolute Median & 899 & 70.58 & 272.66 & [147.95, 413.64]\\
raster & LODO & Global Multiplier & 899 & 36.37 & 133.72 & [111.51, 160.17]\\
raster & LODO & Family Multiplier & 899 & 33.86 & 105.39 & [94.78, 117.01]\\
\bottomrule\end{longtable}}

{\small\setlength{\tabcolsep}{3pt}
\begin{longtable}{@{}lrrrr@{}}
\caption{Per-scene held-scene-out errors for the method multiplier. Native and raster use their own target Gaussian counts.}\\
\toprule Scene & Native mean (\%) & Native median (\%) & Raster mean (\%) & Raster median (\%)\\\midrule\endfirsthead
\toprule Scene & Native mean (\%) & Native median (\%) & Raster mean (\%) & Raster median (\%)\\\midrule\endhead
auditorium & 10.25 & 6.05 & 24.22 & 6.25\\
ballroom & 14.67 & 11.30 & 70.27 & 12.25\\
barn & 17.95 & 11.74 & 17.29 & 10.99\\
bicycle & 27.57 & 13.35 & 34.07 & 17.07\\
bonsai & 16.72 & 10.92 & 19.93 & 11.35\\
caterpillar & 14.80 & 8.93 & 15.33 & 10.29\\
chair & 59.81 & 44.84 & 55.98 & 43.66\\
counter & 14.08 & 9.45 & 13.97 & 10.11\\
courtroom & 19.82 & 10.13 & 66.47 & 10.52\\
drjohnson & 18.26 & 14.89 & 82.04 & 14.95\\
drums & 33.49 & 21.97 & 30.99 & 20.21\\
ficus & 47.66 & 24.14 & 44.46 & 23.10\\
flowers & 22.55 & 23.31 & 25.59 & 24.56\\
garden & 23.57 & 21.43 & 21.92 & 19.50\\
hotdog & 33.19 & 12.87 & 32.67 & 13.68\\
kitchen & 16.45 & 10.98 & 16.22 & 10.91\\
lego & 33.98 & 22.04 & 34.49 & 25.06\\
lighthouse & 19.50 & 15.01 & 20.51 & 15.29\\
materials & 26.57 & 14.92 & 27.70 & 17.43\\
mic & 38.54 & 23.87 & 37.67 & 25.33\\
museum & 33.14 & 14.77 & 51.17 & 15.42\\
palace & 27.67 & 23.89 & 27.47 & 20.66\\
playground & 16.46 & 12.98 & 18.97 & 13.70\\
playroom & 13.18 & 8.76 & 56.16 & 10.10\\
room & 10.92 & 9.97 & 11.20 & 12.26\\
ship & 23.51 & 9.68 & 25.16 & 14.46\\
stump & 25.76 & 19.77 & 29.47 & 20.13\\
temple & 19.68 & 15.83 & 19.17 & 15.34\\
train & 14.70 & 12.82 & 15.57 & 12.88\\
treehill & 20.86 & 16.94 & 22.84 & 20.32\\
truck & 17.11 & 12.38 & 16.92 & 10.00\\
\bottomrule\end{longtable}}

\section{Spatial Allocation and Regional Residuals}\label{app:resourceC}

\subsection{Common frames, samples, and prediction}
The common frame keeps the native XYZ axes. Its fixed bounds are the per-axis 0.5th and 99.5th percentiles of the pooled 2,000 design centers per frame-construction state, padded by 5\% of that span on each side. Points beyond the shifted interior grid enter the underflow or overflow bins. A fixed state-specific random permutation of native IDs assigns the first 2,000 to design and the next four disjoint blocks to fit, query, second fit, and second query, in that order. Cross-state comparisons use the first fit/query pair, and same-state comparisons use both pairs without rotation. The scene-specific block sizes are fixed at 8,285--10,000 centers. Nine states with low native counts do not enter the four-fold domain.

Source allocation and target self-prediction use their respective fit counts. Coarse occupancy assigns equal weight to each occupied coarse cell. Fine occupancy counts occupied subcells on a grid refined by a factor of four per axis and sums those counts by coarse region. For either occupancy predictor, rescale the regional weights to sum to the source fit size. For any resulting count vector $c$ over $R=(k+2)^3$ regions, set $q_r=(c_r+10/R)/(\sum_j c_j+10)$ before scoring independent target queries. The primary setting uses $k=4$, zero shift, and the full fit budget.

\subsection{Regional share gaps and calibration}
For source $a$ and target $b$, let $f_m$ and $u_m$ denote fit and query shares. The held-out regional share gap is $\sum_{r:f_{a,r}>f_{b,r}}(u_{a,r}-u_{b,r})$. Isotonic least squares maps $f_{a,r}$ to $f_{b,r}$ using one observation per region and a common fitted value for tied source shares. We normalize fitted values to sum to one and apply the uniform pseudocount of ten at the target fit size to obtain $\widetilde q$. The calibrated regional residual is $\sum_{r:f_{b,r}>\widetilde q_r}(u_{b,r}-\widetilde q_r)$, with its own target-positive fit selection. The absolute same-state share gap uses two disjoint fit/query pairs from one checkpoint.

For the same-state reference, we apply the identical isotonic calibration and independent-query protocol to two disjoint samples from the same checkpoint. The scene-equal signed residual is 0.405 percentage points, and the reference obtained by taking absolute residuals within each state before aggregation is 0.507 percentage points. The same-state calibration reference maps the first fit block to the second fit block using the identical isotonic fit, pseudocount of ten, and target-positive fit selection, then scores the second independent query block. The four fit/query blocks are disjoint, with no rotation or change of grid or budget. The primary setting covers 828 eligible states from 27 methods and 31 scenes; nine low-population states remain outside the strict four-fold domain. Query residuals retain their signs and can be negative; taking each state's absolute residual before averaging gives a separate sampling/calibration reference. These controls measure sampling variation within one checkpoint.

{\small\setlength{\tabcolsep}{4pt}
\begin{longtable}{@{}lrl@{}}
\caption{Matched calibrated-residual references in percentage points, with scene-equal means. Cross-method results cover 21,298 directed comparisons; same-state references cover 828 states. Intervals use 3,000 scene resamples. The last row subtracts, within each method pair, the larger of the source and target absolute same-state residuals before aggregation.}\label{tab:calibrated_same_state}\\
\toprule Comparison & Residual (pp) & 95\% interval\\\midrule\endfirsthead
\toprule Comparison & Residual (pp) & 95\% interval\\\midrule\endhead
Cross-method & 6.0467 & [4.9614, 7.2226]\\
Same-state: signed residual & 0.4054 & [0.3293, 0.4827]\\
Same-state: absolute residual & 0.5065 & [0.4307, 0.5858]\\
Cross-method minus larger absolute same-state residual & 5.3414 & [4.3315, 6.4401]\\
\bottomrule\end{longtable}}

{\small\setlength{\tabcolsep}{3pt}
\begin{longtable}{@{}lrrrrr@{}}
\caption{All primary scene summaries. Shared prediction uses bits per target point. The held-out share gap and calibrated regional residual are percentage-point differences with their respective fixed selections.}\\
\toprule Scene & Directions & Allocation gain & Self over source & Share gap (pp) & Calibrated residual (pp)\\\midrule\endfirsthead
\caption[]{All primary scene summaries (continued).}\\
\toprule Scene & Directions & Allocation gain & Self over source & Share gap (pp) & Calibrated residual (pp)\\\midrule\endhead
auditorium & 702 & 0.6479 & 0.0414 & 4.7150 & 0.3419\\
ballroom & 702 & 0.1589 & 0.0937 & 9.9865 & 6.4595\\
barn & 702 & 1.2175 & 0.0814 & 9.5137 & 3.3810\\
bicycle & 702 & 0.9446 & 0.1567 & 13.8613 & 5.8408\\
bonsai & 702 & 0.7327 & 0.1650 & 14.8652 & 7.1499\\
caterpillar & 702 & 1.4145 & 0.2075 & 13.4012 & 3.5687\\
chair & 702 & 0.0521 & 0.5780 & 13.5581 & 10.8800\\
counter & 702 & 0.8926 & 0.5327 & 17.8785 & 7.1644\\
courtroom & 702 & 0.2782 & 0.1017 & 11.0200 & 7.1280\\
drjohnson & 702 & 0.1428 & 0.1353 & 12.1033 & 8.3916\\
drums & 650 & 0.1335 & 0.4391 & 13.1250 & 10.3047\\
ficus & 600 & 0.0664 & 0.4647 & 13.5578 & 10.3489\\
flowers & 702 & 0.7868 & 0.1030 & 10.2953 & 3.8540\\
garden & 702 & 1.2146 & 0.1600 & 12.6944 & 2.7166\\
hotdog & 650 & 0.2590 & 0.5549 & 18.9760 & 13.5596\\
kitchen & 702 & 1.4756 & 0.1596 & 10.0065 & 3.0688\\
lego & 650 & 0.1275 & 0.3280 & 11.4566 & 9.0011\\
lighthouse & 702 & 1.9790 & 0.1030 & 6.1975 & 1.5502\\
materials & 650 & 0.1195 & 0.1786 & 10.9891 & 7.9382\\
mic & 600 & 0.3636 & 0.2955 & 15.2951 & 5.8434\\
museum & 702 & 0.1701 & 0.0685 & 9.9042 & 6.4442\\
palace & 702 & 0.4596 & 0.1520 & 13.1516 & 4.8756\\
playground & 702 & 0.9906 & 0.0850 & 11.0314 & 2.4172\\
playroom & 702 & 0.2439 & 0.0769 & 8.2622 & 5.6475\\
room & 702 & 0.4814 & 0.1964 & 15.6425 & 7.3255\\
ship & 650 & 0.1936 & 0.3533 & 16.3135 & 11.8302\\
stump & 702 & 0.9181 & 0.3755 & 20.2534 & 7.3866\\
temple & 702 & 1.4942 & 0.1315 & 8.4394 & 2.6693\\
train & 702 & 2.0909 & 0.1776 & 8.0141 & 2.4755\\
treehill & 702 & 1.2696 & 0.1609 & 9.4285 & 2.8883\\
truck & 702 & 1.0287 & 0.1709 & 14.3845 & 4.9952\\
\bottomrule\end{longtable}}

{\footnotesize\setlength{\tabcolsep}{3pt}
\begin{longtable}{@{}lrll@{}}
\caption{Sensitivity to Gaussian count and image conditions. Close RGB8 PSNR requires an absolute difference of at most 0.6\,dB between the common benchmark scene scores and the same reference-image evaluation domain. The Gaussian count ratio is $\max(N_a,N_b)/\min(N_a,N_b)$.}\label{tab:regional_share_conditions}\\
\toprule Subset & Directions & Allocation gain (bit/point) & Share gap (pp)\\\midrule\endfirsthead
\toprule Subset & Directions & Allocation gain (bit/point) & Share gap (pp)\\\midrule\endhead
All strict & 21298 & 0.7209 [0.5265, 0.9257] & 12.2039 [10.9718, 13.4324]\\
Gaussian count ratio at most 1.25 & 4976 & 0.7173 [0.5261, 0.9169] & 9.9624 [8.7476, 11.2478]\\
Close RGB8 PSNR & 11690 & 0.7368 [0.5402, 0.9449] & 11.6516 [10.4652, 12.8496]\\
\bottomrule\end{longtable}}

\section{Rendering Contributions and Camera Conditions}\label{app:resourceD}

\subsection{Pixel support and compositing}
The footprint acceptance predicate includes native projection, tile clipping, filtering, and acceptance thresholds. Region membership is determined by primitive centers. All Gaussians in the original native state participate in projection, occlusion, and alpha compositing. Design and fit IDs are excluded only when accumulating regional counts $N$, projected support $F$, and visible contribution $V$ over the independent test population, which is their complement in the full native population. The full-pixel alpha consistency check uses the complete, unmodified native state and sums contributions over all native Gaussians before applying the regional accumulation mask.

The fit selection requires at least ten centers in each region for each method and opposite signs of the two methods' within-method count-share differences. It freezes the region pair with the largest smaller absolute difference. On the independent test population, write $\Delta X_m=X_{m,r_1}-X_{m,r_2}$ for the difference of regional shares for $X\in\{N,F,V\}$. Differences of magnitude at most $10^{-12}$ are ties. Eligibility requires opposite nonzero signs of $\Delta N_A$ and $\Delta N_B$, finite $F$ and $V$, and a full-pixel census for $V$ that reproduces native accumulated alpha with mean absolute error at most $10^{-4}$, with an absolute difference of at most $10^{-4}$ between summed primitive contributions and mean native alpha. Order agreement requires equal nonzero signs of $\Delta X_A$ and $\Delta X_B$ for $X=F$ or $V$. The 16-view aggregate protocol averages raw regional totals equally across cameras and then normalizes them to shares.

The 16-view analysis covers 810 states across 30 scenes, with the prescribed sixteen views per state. All 12,960 view-level checks across 810 states passed. Auditorium yielded no eligible regional pairs with opposite native count orderings and was therefore excluded from the conditional-ordering analysis. For HoGS, we locate primitive centers using the world coordinates in the native PLY.

{\footnotesize\setlength{\tabcolsep}{3pt}
\begin{longtable}{@{}llrrl@{}}
\caption{Order agreement at $k=4$ under the 16-view protocol. Rates are scene-equal percentages, and paired differences are in percentage points. The 95\% intervals use 2,000 scene resamples, pairing $F$ and $V$ within each scene.}\\
\toprule Protocol & Measurement & Pairs & Scenes & Estimate [95\% interval]\\\midrule\endfirsthead
\toprule Protocol & Measurement & Pairs & Scenes & Estimate [95\% interval]\\\midrule\endhead
16 views & $F$ agreement & 9,779 & 30 & 87.2291 [84.1795, 90.3354]\\
16 views & $V$ agreement & 9,779 & 30 & 92.4790 [90.6050, 94.2887]\\
16 views & $V-F$ & 9,779 & 30 & 5.2498 [2.2848, 8.2922]\\
\bottomrule\end{longtable}}

{\small\setlength{\tabcolsep}{3pt}
\begin{longtable}{@{}lrrrr@{}}
\caption{Scene-level order agreement at $k=4$ under the 16-view protocol. Rates are percentages and differences are percentage points.}\\
\toprule Scene & Eligible pairs & $F$ agreement & $V$ agreement & $V-F$\\\midrule\endfirsthead
\toprule Scene & Eligible pairs & $F$ agreement & $V$ agreement & $V-F$\\\midrule\endhead
ballroom & 335 & 74.925 & 91.343 & 16.418\\
barn & 325 & 88.615 & 88.923 & 0.308\\
bicycle & 336 & 97.321 & 98.810 & 1.488\\
bonsai & 346 & 93.642 & 96.243 & 2.601\\
caterpillar & 335 & 84.478 & 90.448 & 5.970\\
chair & 343 & 77.843 & 98.834 & 20.991\\
counter & 339 & 92.625 & 93.215 & 0.590\\
courtroom & 335 & 82.687 & 89.552 & 6.866\\
drjohnson & 339 & 89.086 & 93.510 & 4.425\\
drums & 333 & 92.192 & 96.096 & 3.904\\
ficus & 330 & 74.242 & 96.970 & 22.727\\
flowers & 322 & 100.000 & 93.789 & -6.211\\
garden & 338 & 93.195 & 90.237 & -2.959\\
hotdog & 338 & 67.751 & 88.462 & 20.710\\
kitchen & 339 & 97.935 & 95.280 & -2.655\\
lego & 334 & 80.838 & 94.012 & 13.174\\
lighthouse & 295 & 87.797 & 80.678 & -7.119\\
materials & 338 & 83.136 & 96.746 & 13.609\\
mic & 341 & 67.742 & 90.029 & 22.287\\
museum & 335 & 84.478 & 92.239 & 7.761\\
palace & 205 & 89.756 & 78.537 & -11.220\\
playground & 293 & 98.976 & 99.659 & 0.683\\
playroom & 339 & 89.086 & 93.805 & 4.720\\
room & 336 & 96.726 & 96.726 & 0.000\\
ship & 330 & 93.030 & 97.273 & 4.242\\
stump & 348 & 92.816 & 96.264 & 3.448\\
temple & 257 & 89.494 & 90.272 & 0.778\\
train & 328 & 78.659 & 86.280 & 7.622\\
treehill & 338 & 78.107 & 81.657 & 3.550\\
truck & 329 & 99.696 & 98.480 & -1.216\\
\bottomrule\end{longtable}}

A recorded regional comparison pairs GHAP and Mini-Splatting on Counter, using regions 91 and 124.

\subsection{Spatial Grid Resolution}
All three grids use the same world-coordinate bounds, sample split, cameras, and eligibility rules. Region pairs are selected on the fit sample at each resolution, then frozen and evaluated on the independent test sample. The eligible method pairs can therefore differ across resolutions. As $k$ increases from 4 to 16, visible-contribution order agreement falls from 92.48\% to 90.02\%, with close to 10,000 eligible pairs at each resolution.

{\small\setlength{\tabcolsep}{3pt}
\begin{longtable}{@{}lrrr@{}}
\caption{Scene-equal order agreement under different spatial grid resolutions.}\label{tab:e1_grid_scales}\\
\toprule Spatial grid & Projected support $F$ (\%) & Visible contribution $V$ (\%) & Eligible pairs\\\midrule\endfirsthead
\toprule Spatial grid & Projected support $F$ (\%) & Visible contribution $V$ (\%) & Eligible pairs\\\midrule\endhead
$k=4$ & 87.23 & 92.48 & 9,779\\
$k=8$ & 86.04 & 91.68 & 9,996\\
$k=16$ & 83.11 & 90.02 & 9,845\\
\bottomrule\end{longtable}}

\section{Fixed-State Perturbations}\label{app:resourceE}

\subsection{Random deletion and response}
Random deletion covers 837 native-3D states at five fractions, 0.1\%, 1\%, 2.5\%, 5\%, and 10\%, with three seeds and sixteen native evaluation views per state. The original two fractions contain 5,022 state--fraction--seed response records, and the three added fractions contain 7,533. The extended intervention collection additionally includes structured selectors and budget controls.

Each intervention is defined by the actual primitive IDs and removed count, with the original renderer, grid, and background fixed. The actual removed fraction is $q=d/N$. RGB response $P$ averages the before/after MSE equally over the sixteen fixed evaluation views. Each MSE averages over all pixels and three channels of the native floating-point RGB output before display clipping to $[0,1]$ or 8-bit quantization. Alpha change uses MAE. Ground-truth-relative quality cost measures the change in error against the reference image.

\begin{equation}
P_{msq}=\frac{1}{16}\sum_v\frac{\lVert I_{msv}-I_{msv}^{\setminus D_q}\rVert_2^2}{3|\Omega_v|},\qquad q=|D_q|/N_{ms}.
\end{equation}

\subsection{Regional deletion and quality-cost decomposition}
Regional interventions compare fit-frozen monotone-positive residual regions with their complements. Each pair deletes the same absolute number of primitives from one checkpoint. Projected-support and visible-contribution budgets are measured for each deletion.

For $\delta=I^{\setminus D}-I$ and reference $G$, raw MSE cost decomposes as $\Delta\mathrm{MSE}=P+C$, where $C=2\operatorname{mean}((I-G)\delta)$. We pool the prescribed views before converting to PSNR cost. Table entries summarize the RGB/alpha order reversals and the mean positive-region-minus-complement PSNR cost.

{\footnotesize\setlength{\tabcolsep}{3pt}
\begin{longtable}{@{}llll@{}}
\caption{Additional measured fixed-state effects. Stable RGB/alpha reversal requires a consistent direction across the three seeds; regional cost uses paired same-count deletions.}\\
\toprule Dose & Measurement & Estimate & Scene interval\\\midrule\endfirsthead
\toprule Dose & Measurement & Estimate & Scene interval\\\midrule\endhead
0.1\% & RGB/alpha stable order reversal & 11.975\% & [10.394, 13.694]\\
0.1\% & Regional raw PSNR cost difference & -0.000944 dB & [-0.001615, -0.000310]\\
1\% & RGB/alpha stable order reversal & 18.445\% & [16.395, 20.844]\\
1\% & Regional raw PSNR cost difference & -0.030330 dB & [-0.052680, -0.013138]\\
\bottomrule\end{longtable}}

\section{Cross-Scene Deletion Response Prediction}\label{app:resourceF}

\subsection{Inputs and scoring}
Let $a_{ms}=P_{ms}^{\mathrm{small}}/q_{ms}^{\mathrm{small}}$. The donor set $D_m$ contains the 26 methods other than the target and is fixed across scenes. The scene scale and historical response multiplier are:
\begin{equation}
\begin{aligned}
b_{s,D_m}&=\operatorname*{median}_{j\in D_m}a_{js},\\
\gamma_{m,-s,D_m}&=\operatorname*{median}_{t\ne s}\frac{a_{mt}}{b_{t,D_m}},\\
\widehat P_{ms}^{\mathrm{large}}&=q_{ms}^{\mathrm{large}}b_{s,D_m}\gamma_{m,-s,D_m}.
\end{aligned}
\end{equation}

The primary split uses the mean of small-fraction seeds 0 and 1 to predict large-fraction seed 2.

Predictors use the random-deletion measurements and actual removed fractions defined above. In the reverse split, small-dose seed 2 predicts the mean of large-dose seeds 0 and 1.

Scale predicts $\widehat P_{ms}=q^{\mathrm{large}}_{ms}b_{s,D_m}$. N-current multiplies Scale by $\exp(\beta_0+\beta_1\log r_{ms})$, where $r_{mt}=N_{mt}/\operatorname{median}_{j\in D_m}N_{jt}$. For each held-out scene and fixed donor assignment, ordinary least squares pools all target methods and the thirty source scenes. N-history uses $\kappa_{m,-s}=\operatorname{median}_{t\ne s}r_{mt}$, refits the same log-response regression with $\log\kappa_{m,-s}$ as the predictor on every source-scene row for method $m$, and multiplies Scale by the exponential of its fitted value. Historical-response calibration uses $\gamma_{m,-s,D_m}$.

For each state and donor assignment, the absolute prediction error is $|\widehat P_{ms}-P_{ms}|$.

At each budget below 26, twenty predeclared nested permutations determine donors. The complete 26-donor pool is used once. Repeats first average absolute errors within each state, followed by method-equal scene means and scene-equal summaries. Scene intervals use 2,000 resamples and a fixed seed.

{\scriptsize\setlength{\tabcolsep}{2pt}
\begin{longtable}{@{}llrrrrl@{}}
\caption{Original 0.1\% to 1\% experiment: Raw MAE for both seed splits with 26 donors, in units of \(10^{-6}\). N-current uses the held-out scene count ratio, N-history uses the historical count ratio, and Historical response uses the historical response multiplier. Differences subtract N-current from Historical response. Brackets give paired 95\% scene-resampling intervals.}\\
\toprule Split & Dataset & Scale & N-current & N-history & Historical response & Difference [95\% interval]\\\midrule\endfirsthead
\toprule Split & Dataset & Scale & N-current & N-history & Historical response & Difference [95\% interval]\\\midrule\endhead
Primary ($0,1\to2$) & All 31 scenes & 10.8343 & 8.8267 & 8.9061 & 8.0801 & -0.7466 [-1.118, -0.381]\\
Primary ($0,1\to2$) & Mip-NeRF 360 & 10.8495 & 8.3583 & 8.6057 & 7.3402 & -1.0182 [-1.709, -0.413]\\
Primary ($0,1\to2$) & Tanks \& Temples & 17.6162 & 14.9369 & 14.9442 & 13.7369 & -1.2000 [-1.739, -0.587]\\
Primary ($0,1\to2$) & NeRF-Synthetic & 2.7146 & 1.8127 & 1.8408 & 1.9106 & 0.0978 [-0.055, 0.262]\\
Primary ($0,1\to2$) & Deep Blending & 2.5540 & 2.3283 & 2.2899 & 2.1471 & -0.1812 [-0.500, 0.138]\\
Reverse ($2\to0,1$) & All 31 scenes & 11.9113 & 10.1902 & 10.2958 & 9.3266 & -0.8636 [-1.442, -0.351]\\
Reverse ($2\to0,1$) & Mip-NeRF 360 & 12.8751 & 10.4191 & 10.7061 & 8.9296 & -1.4895 [-3.038, -0.320]\\
Reverse ($2\to0,1$) & Tanks \& Temples & 18.9548 & 16.9841 & 17.0494 & 15.8742 & -1.1100 [-1.762, -0.393]\\
Reverse ($2\to0,1$) & NeRF-Synthetic & 2.5135 & 1.6960 & 1.6819 & 1.7247 & 0.0287 [-0.198, 0.206]\\
Reverse ($2\to0,1$) & Deep Blending & 2.9041 & 2.3728 & 2.3838 & 2.2352 & -0.1375 [-0.296, 0.021]\\
\bottomrule\end{longtable}}

{\scriptsize\setlength{\tabcolsep}{2pt}
\begin{longtable}{@{}lrrrrlrlrl@{}}
\caption{Fixed-\(K\) comparison with shared donor identities. Raw MAE and paired 95\% intervals for $\Delta\mathrm{MAE}=\mathrm{MAE}_{\mathrm{historical}}-\mathrm{MAE}_{\mathrm{count}}$ use units of $10^{-6}$. Dataset-specific relative error reductions are reported separately in percent.}\\
\toprule Split & $K$ & \multicolumn{3}{c}{Raw MAE ($10^{-6}$)} & \shortstack{All-scene $\Delta$MAE\\95\% CI} & \multicolumn{2}{c}{Mip-NeRF 360} & \multicolumn{2}{c}{Tanks \& Temples}\\
\cmidrule(lr){3-5}\cmidrule(lr){7-8}\cmidrule(lr){9-10}
 & & Scale & Count & Historical & & \shortstack{Reduction\\(\%)} & \shortstack{$\Delta$MAE\\95\% CI} & \shortstack{Reduction\\(\%)} & \shortstack{$\Delta$MAE\\95\% CI}\\\midrule\endfirsthead
\toprule Split & $K$ & \multicolumn{3}{c}{Raw MAE ($10^{-6}$)} & \shortstack{All-scene $\Delta$MAE\\95\% CI} & \multicolumn{2}{c}{Mip-NeRF 360} & \multicolumn{2}{c}{Tanks \& Temples}\\
\cmidrule(lr){3-5}\cmidrule(lr){7-8}\cmidrule(lr){9-10}
 & & Scale & Count & Historical & & \shortstack{Reduction\\(\%)} & \shortstack{$\Delta$MAE\\95\% CI} & \shortstack{Reduction\\(\%)} & \shortstack{$\Delta$MAE\\95\% CI}\\\midrule\endhead
Primary ($0,1\to2$) & 1 & 22.9097 & 16.8542 & 14.8830 & [-3.568, -0.761] & 15.7\% & [-3.595, -0.591] & 11.5\% & [-7.078, -1.193]\\
Primary ($0,1\to2$) & 2 & 22.0797 & 18.1789 & 14.8982 & [-7.331, -0.955] & 17.8\% & [-3.352, -0.893] & 18.8\% & [-16.641, -1.452]\\
Primary ($0,1\to2$) & 4 & 12.0176 & 10.2687 & 9.2394 & [-1.491, -0.606] & 13.5\% & [-2.146, -0.531] & 9.5\% & [-2.334, -0.998]\\
Primary ($0,1\to2$) & 8 & 11.2787 & 9.4259 & 8.5577 & [-1.230, -0.515] & 14.2\% & [-2.012, -0.564] & 8.0\% & [-1.737, -0.753]\\
Primary ($0,1\to2$) & 26 & 10.8343 & 8.8267 & 8.0801 & [-1.118, -0.381] & 12.2\% & [-1.709, -0.413] & 8.0\% & [-1.739, -0.587]\\
Reverse ($2\to0,1$) & 1 & 17.5347 & 15.3418 & 14.2072 & [-1.844, -0.502] & 12.6\% & [-3.257, -0.578] & 6.0\% & [-2.897, -0.476]\\
Reverse ($2\to0,1$) & 2 & 16.0737 & 14.2018 & 13.0996 & [-1.584, -0.654] & 12.7\% & [-2.715, -0.714] & 6.0\% & [-2.111, -0.824]\\
Reverse ($2\to0,1$) & 4 & 12.7784 & 11.2369 & 10.3384 & [-1.370, -0.472] & 12.8\% & [-2.654, -0.484] & 6.4\% & [-1.685, -0.594]\\
Reverse ($2\to0,1$) & 8 & 12.3359 & 10.7114 & 9.8116 & [-1.380, -0.482] & 13.7\% & [-2.707, -0.534] & 6.6\% & [-1.683, -0.583]\\
Reverse ($2\to0,1$) & 26 & 11.9113 & 10.1902 & 9.3266 & [-1.442, -0.351] & 14.3\% & [-3.038, -0.320] & 6.5\% & [-1.762, -0.393]\\
\bottomrule\end{longtable}}

\begin{table}[htbp]\centering\small\setlength{\tabcolsep}{3pt}
\caption{Prediction of deletion responses on held-out scenes. Raw MAE weights scenes equally and uses the primary random seed split and all 26 donor methods. Change is relative to count calibration; negative values indicate lower error for historical-response calibration.}\label{tab:resource_response}
\begin{tabular}{@{}lrrr@{}}\toprule Dataset & \shortstack{Count\\calibration} & \shortstack{Historical-response\\calibration} & Change\\\midrule
Mip-NeRF 360 & \(8.3583\times 10^{-6}\) & \(7.3402\times 10^{-6}\) & -12.2\%\\
Tanks \& Temples & \(1.4937\times 10^{-5}\) & \(1.3737\times 10^{-5}\) & -8.0\%\\
NeRF-Synthetic & \(1.8127\times 10^{-6}\) & \(1.9106\times 10^{-6}\) & +5.4\%\\
Deep Blending & \(2.3283\times 10^{-6}\) & \(2.1471\times 10^{-6}\) & -7.8\%\\
All 31 scenes & \(8.8267\times 10^{-6}\) & \(8.0801\times 10^{-6}\) & -8.5\%\\
\bottomrule\end{tabular}\end{table}

\subsection{Prediction across deletion fractions}\label{app:crossdose}

We separately use the original 0.1\% and 1\% responses to predict the 2.5\%, 5\%, and 10\% targets, using the two seed splits, 26 donors, and scene-equal Raw MAE defined above. Historical multipliers and count calibration use source-fraction measurements; target-fraction responses are used for scoring.

{\footnotesize\setlength{\tabcolsep}{3pt}
\begin{longtable}{@{}llrrrl@{}}
\caption{Cross-fraction prediction on 27 methods, 837 states, and 31 scenes. Raw MAE and paired 95\% scene-resampling intervals for historical response minus count calibration use units of $10^{-6}$. Reduction is a percentage; positive values indicate lower error for historical responses.}\label{tab:crossdose_complete}\\
\toprule Source $\to$ target & Split & Count MAE & Hist. MAE & Reduction & Difference: 95\% interval\\\midrule\endfirsthead
\toprule Source $\to$ target & Split & Count MAE & Hist. MAE & Reduction & Difference: 95\% interval\\\midrule\endhead
0.1\% $\to$ 1\% & Primary & 8.8267 & 8.0801 & +8.46 & [-1.1180, -0.3810]\\
0.1\% $\to$ 1\% & Reverse & 10.1902 & 9.3266 & +8.47 & [-1.4420, -0.3510]\\
0.1\% $\to$ 2.5\% & Primary & 28.5979 & 26.7110 & +6.60 & [-3.0268, -0.8385]\\
0.1\% $\to$ 2.5\% & Reverse & 25.2746 & 24.4696 & +3.18 & [-1.7178, +0.1013]\\
0.1\% $\to$ 5\% & Primary & 64.9290 & 62.2131 & +4.18 & [-4.3248, -1.1488]\\
0.1\% $\to$ 5\% & Reverse & 56.3107 & 55.8225 & +0.87 & [-1.7977, +0.7846]\\
0.1\% $\to$ 10\% & Primary & 161.2756 & 162.9698 & -1.05 & [-0.3890, +4.0277]\\
0.1\% $\to$ 10\% & Reverse & 149.2003 & 153.5873 & -2.94 & [+2.0932, +6.8153]\\
1\% $\to$ 2.5\% & Primary & 26.7357 & 23.5121 & +12.06 & [-4.9315, -1.6913]\\
1\% $\to$ 2.5\% & Reverse & 22.0869 & 20.0984 & +9.00 & [-3.5378, -0.5578]\\
1\% $\to$ 5\% & Primary & 58.8381 & 52.7406 & +10.36 & [-9.3889, -3.2216]\\
1\% $\to$ 5\% & Reverse & 46.7449 & 43.0365 & +7.93 & [-6.4123, -1.2459]\\
1\% $\to$ 10\% & Primary & 142.0849 & 139.3223 & +1.94 & [-6.7874, +0.8423]\\
1\% $\to$ 10\% & Reverse & 122.4446 & 121.3152 & +0.92 & [-5.0937, +2.7699]\\
\bottomrule\end{longtable}}

Direct-response comparisons pair the same state and random seed. Increasing deletion from 2.5\% to 10\% gives a median ratio of 1.225 in RGB response per unit actual removed fraction, an increase of 22.5\%.

\section{Additional Asset-Reuse Studies}\label{app:resourceG}

\subsection{Foreground recomposition and primitive roles}
We use retained foreground-task states to study foreground recomposition under changed backgrounds and background-conditioned attribute organization on fixed or retrained carriers. The foreground cohort includes 240 states from 30 methods across eight NeRF-Synthetic scenes, with sixteen cameras and premultiplied-RGBA targets. Recomposition changes the output background with the field fixed. Let $A_v(p)$ be native accumulated alpha and $M_v(p)$ the target soft matte at pixel $p$ in view $v$. Background excess $B_{\mathrm{err}}$ and foreground deficit $F_{\mathrm{err}}$ are
\[
\begin{aligned}
\Omega_v^B&=\{p:M_v(p)<0.01\},\qquad
\Omega_v^F=\{p:M_v(p)>0.99\},\\
B_{\mathrm{err}}&=\frac1{16}\sum_{v=1}^{16}
\frac{\sum_{p\in\Omega_v^B}[A_v(p)-M_v(p)]_+}{|\Omega_v^B|},\\
F_{\mathrm{err}}&=\frac1{16}\sum_{v=1}^{16}
\frac{\sum_{p\in\Omega_v^F}[M_v(p)-A_v(p)]_+}{|\Omega_v^F|},
\end{aligned}
\]
where $[x]_+=\max(x,0)$. Each view is normalized by its corresponding support pixel count before equal-view averaging. The differences use the original soft-matte values; pixels with $0.01\leq M_v(p)\leq0.99$ are outside both supports.

The quality set uses black-background PSNR within 0.6 dB of each scene's best. Among 61 selected states, ten from five methods have background excess at least 0.05, across three scenes. Fixed-state deletions compare selected native-scale groups with same-count projected-footprint controls.
\begin{figure}[H]\centering\includegraphics[width=.9\textwidth]{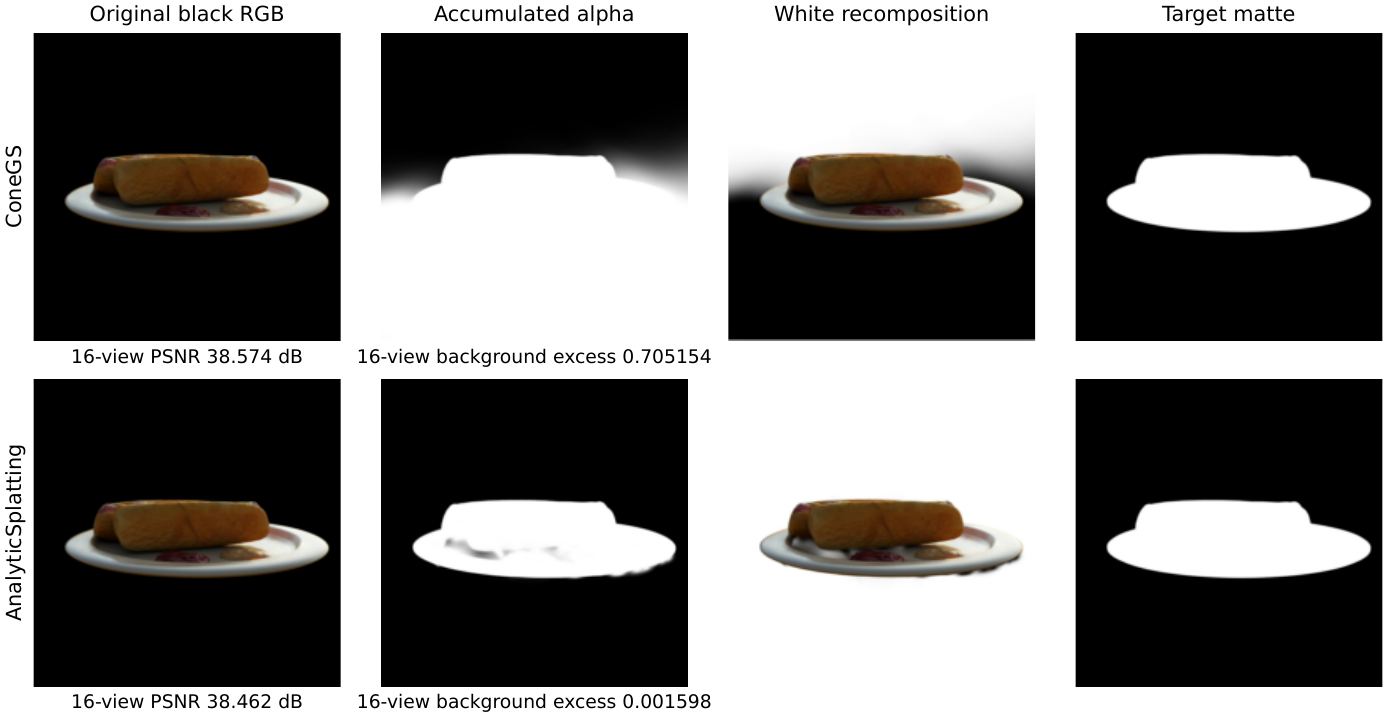}
\caption{Hotdog at camera 0. The same field supplies original RGB, accumulated alpha, and white-background recomposition.}\end{figure}

{\small\setlength{\tabcolsep}{3pt}
\begin{longtable}{@{}lrrrr@{}}
\caption{Foreground quality sets selected by black-background PSNR.}\\
\toprule Scene & Task states & Quality members & $B_{\mathrm{err}}\geq0.05$ & Median background excess\\\midrule\endfirsthead
\toprule Scene & Task states & Quality members & $B_{\mathrm{err}}\geq0.05$ & Median background excess\\\midrule\endhead
Chair & 30 & 8 & 0 & 0.000071\\
Drums & 30 & 2 & 0 & 0.008231\\
Ficus & 30 & 6 & 0 & 0.000330\\
Hotdog & 30 & 14 & 4 & 0.003414\\
Lego & 30 & 6 & 2 & 0.020389\\
Materials & 30 & 2 & 0 & 0.002590\\
Mic & 30 & 8 & 0 & 0.003017\\
Ship & 30 & 15 & 4 & 0.000938\\
\bottomrule\end{longtable}}

{\footnotesize\setlength{\tabcolsep}{3pt}
\begin{longtable}{@{}lrrrrr@{}}
\caption{Twelve checkpoints at the 0.1\% deletion fraction. Scale and footprint columns use the same removed count within each state. Positive $\Delta B_{\mathrm{err}}$ denotes reduced background excess; positive $\Delta F_{\mathrm{err}}$ denotes increased foreground deficit.}\\
\toprule State & Removed & Scale $\Delta B_{\mathrm{err}}$ & Footprint $\Delta B_{\mathrm{err}}$ & Scale $\Delta F_{\mathrm{err}}$ & Scale direct LPIPS\\\midrule\endfirsthead
\toprule State & Removed & Scale $\Delta B_{\mathrm{err}}$ & Footprint $\Delta B_{\mathrm{err}}$ & Scale $\Delta F_{\mathrm{err}}$ & Scale direct LPIPS\\\midrule\endhead
AnalyticSplatting/Drums & 391 & 0.000218 & 0.000029 & 0.002530 & 0.003090\\
AnalyticSplatting/Hotdog & 172 & 0.000010 & 0.000014 & 0.006011 & 0.000499\\
ConeGS/Drums & 49 & 0.336849 & 0.406517 & 0.003231 & 0.000186\\
ConeGS/Hotdog & 65 & 0.149728 & 0.150912 & 0.000195 & 0.000019\\
GaussianPro/Lego & 1003 & 0.000630 & 0.001373 & 0.000898 & 0.000305\\
GaussianPro/Mic & 1132 & 0.000301 & 0.000234 & 0.000112 & 0.000082\\
MiniSplatting/Drums & 104 & 0.027816 & 0.038656 & 0.000085 & 0.000160\\
MiniSplatting/Hotdog & 107 & 0.013613 & 0.023949 & 0.000142 & 0.000168\\
PixelGS/Lego & 980 & 0.001817 & 0.003523 & 0.001376 & 0.000333\\
PixelGS/Mic & 456 & 0.000065 & 0.000109 & 0.000175 & 0.000093\\
ReactGS/Lego & 491 & 0.001742 & 0.012794 & 0.000206 & 0.000053\\
ReactGS/Mic & 239 & 0.000851 & 0.002092 & 0.000070 & 0.000012\\
\bottomrule\end{longtable}}

For ConeGS/Drums, removing 49 primitives reduces background excess by 0.3368 with direct original-background LPIPS 0.000186. The corresponding scale group in AnalyticSplatting/Drums primarily changes foreground. Other states have smaller effects, and stronger removal brings image and foreground costs. This study localizes task-specific effects of selected groups inside a fixed checkpoint.

\subsection{Background-conditioned attribute organization}
Under black-background training, four paired AnalyticSplatting/ConeGS scene--seed settings retain close black RGB with large coverage differences. Fixed gray reverses the method ordering, and random RGB brings background excess to approximately $1.25\times10^{-5}$--$7.09\times10^{-5}$. The mean signed between-method gap changes from +0.39604 under black to -0.01174 under gray; the random-background mean absolute gap is $1.42\times10^{-5}$.

Attribute-only refinement adjusts opacity and SH on six original task checkpoints under the three backgrounds, with geometry, population, enabled SH degree, cameras and applicable filters fixed in all eighteen branches. Under random RGB, four initially higher-error ConeGS/MiniSplatting states reach background excess 0.000053--0.000915. Hotdog black-target PSNR costs are 1.076--2.102 dB, while Lego costs are 0.089--0.150 dB. Rendered coverage can therefore change on a fixed geometric carrier, with state-dependent image and foreground trade-offs.
\begin{figure}[H]\centering\includegraphics[width=\textwidth]{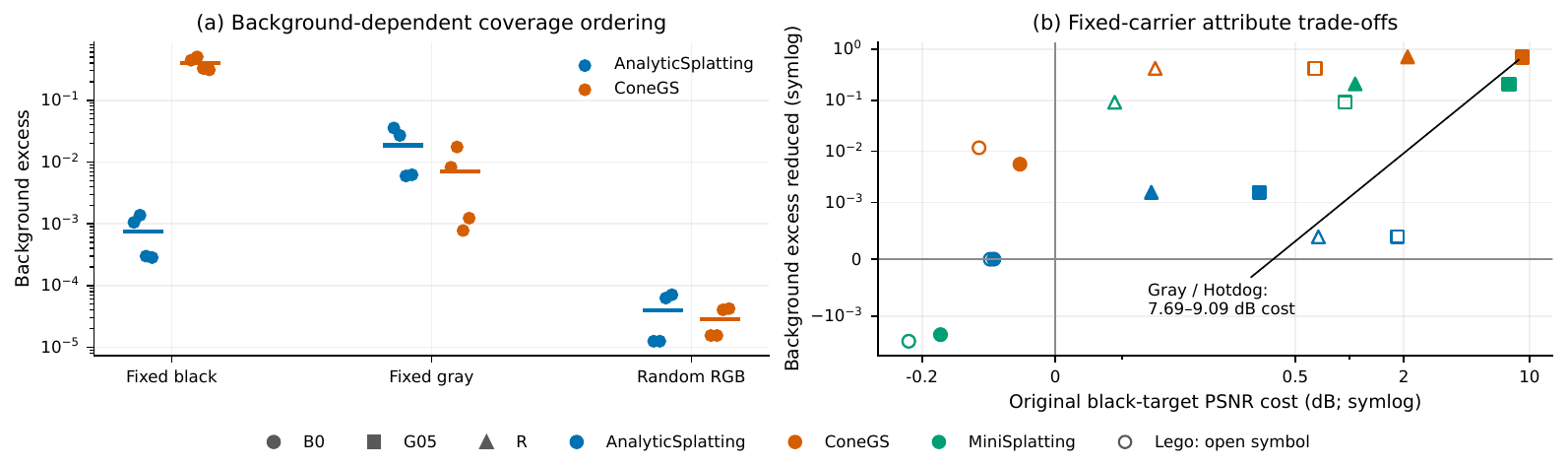}
\caption{Background training and fixed-carrier refinement at the sixteen-camera endpoints, including 24 paired training endpoints and 18 refinement branches.}\end{figure}

The paired from-scratch study trains AnalyticSplatting and ConeGS on Hotdog and Lego with seeds 0 and 1, using 30,000 Gaussian updates per run. Backgrounds are black (B0), fixed gray (G05, RGB 0.5 in each channel), or random RGB (R, independently sampled from Uniform[0,1] per channel at each update). The three runs for each method--scene--seed setting share native initialization. Filtering and density control follow each method's implementation.

Training premultiplies foreground RGB by its matte and uses the same sampled background for the target and prediction. Training uses only training-set RGBA. The objective combines full-image RGB L1/SSIM and native regularization. Endpoint scores pool MSE across sixteen cameras before conversion to PSNR. Tables show display-clamped scores.

Fixed-carrier refinement branches six retained task checkpoints into the three backgrounds for 3,000 updates per branch. Only opacity and enabled SH coefficients are optimized. Position, scale, rotation, population, enabled SH degree, cameras, and applicable filter geometry stay fixed, with density control and geometry refresh disabled. Trajectories use a fixed four-view subset.

{\small\setlength{\tabcolsep}{3pt}
\begin{longtable}{@{}lllrrrrrrr@{}}
\caption{Paired from-scratch endpoints at 30k updates. Image scores use fixed black, gray, and white targets.}\\
\toprule Method & Scene & Seed & Bg. & $B_{\mathrm{err}}$ & $F_{\mathrm{err}}$ & Matte MAE & Black & Gray & White\\\midrule\endfirsthead
\toprule Method & Scene & Seed & Bg. & $B_{\mathrm{err}}$ & $F_{\mathrm{err}}$ & Matte MAE & Black & Gray & White\\\midrule\endhead
AnalyticSplatting~\cite{liang2024analyticsplatting} & Hotdog & 0 & B0 & 0.001053 & 0.009185 & 0.003764 & 38.492 & 33.417 & 28.493\\
AnalyticSplatting & Hotdog & 0 & G05 & 0.035570 & 0.000464 & 0.027277 & 22.197 & 38.827 & 22.199\\
AnalyticSplatting & Hotdog & 0 & R & 1.25e-05 & 0.000304 & 0.000358 & 38.431 & 38.614 & 38.317\\
AnalyticSplatting & Hotdog & 1 & B0 & 0.001377 & 0.008135 & 0.003791 & 38.496 & 33.246 & 28.274\\
AnalyticSplatting & Hotdog & 1 & G05 & 0.026956 & 0.000470 & 0.021215 & 23.252 & 38.803 & 23.242\\
AnalyticSplatting & Hotdog & 1 & R & 1.26e-05 & 0.000337 & 0.000365 & 38.384 & 38.558 & 38.263\\
AnalyticSplatting & Lego & 0 & B0 & 0.000299 & 0.017279 & 0.006175 & 38.202 & 32.344 & 27.095\\
AnalyticSplatting & Lego & 0 & G05 & 0.005947 & 0.004975 & 0.007089 & 29.437 & 37.855 & 29.353\\
AnalyticSplatting & Lego & 0 & R & 6.27e-05 & 0.001040 & 0.000984 & 37.696 & 38.122 & 37.184\\
AnalyticSplatting & Lego & 1 & B0 & 0.000284 & 0.017098 & 0.006085 & 38.117 & 32.386 & 27.183\\
AnalyticSplatting & Lego & 1 & G05 & 0.006216 & 0.004470 & 0.007067 & 29.307 & 37.966 & 29.209\\
AnalyticSplatting & Lego & 1 & R & 7.09e-05 & 0.001019 & 0.000989 & 37.795 & 38.238 & 37.224\\
ConeGS~\cite{baranowski2025conegs} & Hotdog & 0 & B0 & 0.444952 & 0.000659 & 0.303234 & 38.621 & 11.743 & 5.728\\
ConeGS & Hotdog & 0 & G05 & 0.008226 & 0.004613 & 0.008636 & 28.743 & 38.699 & 28.763\\
ConeGS & Hotdog & 0 & R & 1.55e-05 & 0.000698 & 0.000537 & 38.223 & 38.495 & 38.103\\
ConeGS & Hotdog & 1 & B0 & 0.503786 & 0.000375 & 0.348082 & 38.581 & 10.992 & 4.976\\
ConeGS & Hotdog & 1 & G05 & 0.017511 & 0.005736 & 0.016098 & 25.419 & 38.724 & 25.408\\
ConeGS & Hotdog & 1 & R & 1.55e-05 & 0.000734 & 0.000547 & 38.246 & 38.504 & 38.108\\
ConeGS & Lego & 0 & B0 & 0.327757 & 0.002421 & 0.229713 & 38.753 & 14.408 & 8.397\\
ConeGS & Lego & 0 & G05 & 0.000777 & 0.012274 & 0.005532 & 33.948 & 39.100 & 33.795\\
ConeGS & Lego & 0 & R & 4.04e-05 & 0.001142 & 0.001047 & 38.480 & 39.085 & 38.113\\
ConeGS & Lego & 1 & B0 & 0.310683 & 0.002513 & 0.217358 & 38.682 & 14.971 & 8.961\\
ConeGS & Lego & 1 & G05 & 0.001234 & 0.013465 & 0.006356 & 32.872 & 39.047 & 32.849\\
ConeGS & Lego & 1 & R & 4.23e-05 & 0.001149 & 0.001061 & 38.388 & 38.999 & 38.028\\
\bottomrule\end{longtable}}

{\small\setlength{\tabcolsep}{3pt}
\begin{longtable}{@{}llrrrr@{}}
\caption{Same-scene, same-seed, same-background method comparisons. The background gap is $B_{\mathrm{err}}(\text{ConeGS})-B_{\mathrm{err}}(\text{AnalyticSplatting})$; direct RGB compares their black-background outputs.}\\
\toprule Scene & Seed & Bg. & Background gap & Direct RGB PSNR & Direct RGB LPIPS\\\midrule\endfirsthead
\toprule Scene & Seed & Bg. & Background gap & Direct RGB PSNR & Direct RGB LPIPS\\\midrule\endhead
Hotdog & 0 & B0 & 0.443898 & 45.509 & 0.002910\\
Hotdog & 0 & G05 & -0.027344 & 23.845 & 0.045495\\
Hotdog & 0 & R & 2.98e-06 & 46.193 & 0.003040\\
Hotdog & 1 & B0 & 0.502409 & 45.238 & 0.002917\\
Hotdog & 1 & G05 & -0.009445 & 27.878 & 0.029597\\
Hotdog & 1 & R & 2.96e-06 & 46.136 & 0.003142\\
Lego & 0 & B0 & 0.327458 & 43.012 & 0.003140\\
Lego & 0 & G05 & -0.005170 & 30.159 & 0.019453\\
Lego & 0 & R & -2.23e-05 & 42.407 & 0.003969\\
Lego & 1 & B0 & 0.310399 & 42.820 & 0.003433\\
Lego & 1 & G05 & -0.004983 & 30.030 & 0.019105\\
Lego & 1 & R & -2.86e-05 & 42.651 & 0.003647\\
\bottomrule\end{longtable}}

{\small\setlength{\tabcolsep}{3pt}
\begin{longtable}{@{}lllrr@{}}
\caption{Within-setting color and variation contrasts. Negative values indicate lower background excess.}\\
\toprule Method & Scene & Seed & $B_{\mathrm{err}}({\rm G05})-B_{\mathrm{err}}({\rm B0})$ & $B_{\mathrm{err}}({\rm R})-B_{\mathrm{err}}({\rm G05})$\\\midrule\endfirsthead
\toprule Method & Scene & Seed & $B_{\mathrm{err}}({\rm G05})-B_{\mathrm{err}}({\rm B0})$ & $B_{\mathrm{err}}({\rm R})-B_{\mathrm{err}}({\rm G05})$\\\midrule\endhead
AnalyticSplatting & Hotdog & 0 & 0.034517 & -0.035557\\
AnalyticSplatting & Hotdog & 1 & 0.025579 & -0.026943\\
AnalyticSplatting & Lego & 0 & 0.005648 & -0.005885\\
AnalyticSplatting & Lego & 1 & 0.005932 & -0.006145\\
ConeGS & Hotdog & 0 & -0.436726 & -0.008210\\
ConeGS & Hotdog & 1 & -0.486275 & -0.017495\\
ConeGS & Lego & 0 & -0.326980 & -0.000737\\
ConeGS & Lego & 1 & -0.309449 & -0.001191\\
\bottomrule\end{longtable}}

{\small\setlength{\tabcolsep}{3pt}
\begin{longtable}{@{}llrrrrrr@{}}
\caption{Fixed-carrier endpoints at 3k updates. Positive $\Delta B_{\mathrm{err}}$ denotes reduced background excess; positive $\Delta F_{\mathrm{err}}$ denotes increased foreground deficit; positive black-target PSNR cost denotes lower image quality than the original state.}\\
\toprule State & Bg. & Initial $B_{\mathrm{err}}$ & Final $B_{\mathrm{err}}$ & $\Delta B_{\mathrm{err}}$ & $\Delta F_{\mathrm{err}}$ & PSNR cost & Direct LPIPS\\\midrule\endfirsthead
\toprule State & Bg. & Initial $B_{\mathrm{err}}$ & Final $B_{\mathrm{err}}$ & $\Delta B_{\mathrm{err}}$ & $\Delta F_{\mathrm{err}}$ & PSNR cost & Direct LPIPS\\\midrule\endhead
AnalyticSplatting/Hotdog & B0 & 0.001598 & 0.001598 & 4.06e-07 & -6.45e-05 & -0.092 & 0.000324\\
AnalyticSplatting/Hotdog & G05 & 0.001598 & 2.35e-05 & 0.001575 & -0.004291 & +0.314 & 0.001116\\
AnalyticSplatting/Hotdog & R & 0.001598 & 2.43e-05 & 0.001574 & -0.005232 & +0.144 & 0.000877\\
AnalyticSplatting/Lego & B0 & 0.000457 & 0.000458 & -1.43e-06 & -0.000101 & -0.098 & 0.000200\\
AnalyticSplatting/Lego & G05 & 0.000457 & 5.95e-05 & 0.000397 & -0.006452 & +1.851 & 0.002811\\
AnalyticSplatting/Lego & R & 0.000457 & 6.27e-05 & 0.000394 & -0.009329 & +0.672 & 0.001313\\
ConeGS/Hotdog & B0 & 0.705154 & 0.699560 & 0.005594 & 8.14e-06 & -0.053 & 0.000590\\
ConeGS/Hotdog & G05 & 0.705154 & 0.007149 & 0.698005 & 0.004616 & +9.090 & 0.014148\\
ConeGS/Hotdog & R & 0.705154 & 0.000915 & 0.704239 & 0.001714 & +2.102 & 0.004328\\
ConeGS/Lego & B0 & 0.419939 & 0.408222 & 0.011717 & 0.000115 & -0.114 & 0.000439\\
ConeGS/Lego & G05 & 0.419939 & 0.000104 & 0.419835 & 0.002745 & +0.643 & 0.001438\\
ConeGS/Lego & R & 0.419939 & 0.000168 & 0.419771 & 0.000207 & +0.150 & 0.000965\\
MiniSplatting/Hotdog & B0 & 0.208784 & 0.211111 & -0.002328 & 1.41e-05 & -0.172 & 0.000633\\
MiniSplatting/Hotdog & G05 & 0.208784 & 0.005819 & 0.202965 & 0.000921 & +7.687 & 0.011839\\
MiniSplatting/Hotdog & R & 0.208784 & 0.000421 & 0.208363 & 0.001462 & +1.076 & 0.004176\\
MiniSplatting/Lego & B0 & 0.091135 & 0.094263 & -0.003128 & 1.38e-05 & -0.220 & 0.000424\\
MiniSplatting/Lego & G05 & 0.091135 & 0.000265 & 0.090870 & 0.000504 & +0.943 & 0.002225\\
MiniSplatting/Lego & R & 0.091135 & 5.28e-05 & 0.091082 & 0.000264 & +0.089 & 0.000876\\
\bottomrule\end{longtable}}

{\small\setlength{\tabcolsep}{3pt}
\begin{longtable}{@{}llrrrrrr@{}}
\caption{Fixed-carrier task scores and unchanged nominal population. Black, gray and white are display-clamped PSNR (dB).}\\
\toprule State & Bg. & Population & $F_{\mathrm{err}}$ & Matte MAE & Black & Gray & White\\\midrule\endfirsthead
\toprule State & Bg. & Population & $F_{\mathrm{err}}$ & Matte MAE & Black & Gray & White\\\midrule\endhead
AnalyticSplatting/Hotdog & B0 & 172611 & 0.007607 & 0.003860 & 38.555 & 32.953 & 27.888\\
AnalyticSplatting/Hotdog & G05 & 172611 & 0.003381 & 0.001330 & 38.148 & 37.996 & 35.980\\
AnalyticSplatting/Hotdog & R & 172611 & 0.002440 & 0.001037 & 38.318 & 38.049 & 36.377\\
AnalyticSplatting/Lego & B0 & 283455 & 0.019065 & 0.006809 & 38.296 & 31.603 & 26.229\\
AnalyticSplatting/Lego & G05 & 283455 & 0.012714 & 0.004674 & 36.347 & 35.179 & 30.159\\
AnalyticSplatting/Lego & R & 283455 & 0.009837 & 0.003665 & 37.526 & 35.100 & 30.385\\
ConeGS/Hotdog & B0 & 65693 & 0.000427 & 0.472478 & 38.627 & 9.571 & 3.554\\
ConeGS/Hotdog & G05 & 65693 & 0.005035 & 0.007826 & 29.484 & 38.311 & 29.281\\
ConeGS/Hotdog & R & 65693 & 0.002133 & 0.001794 & 36.472 & 37.910 & 35.110\\
ConeGS/Lego & B0 & 140881 & 0.002018 & 0.284497 & 38.815 & 13.151 & 7.137\\
ConeGS/Lego & G05 & 140881 & 0.004649 & 0.002352 & 38.057 & 38.913 & 36.936\\
ConeGS/Lego & R & 140881 & 0.002110 & 0.001491 & 38.551 & 38.832 & 37.074\\
MiniSplatting/Hotdog & B0 & 107855 & 0.000369 & 0.146899 & 38.234 & 14.795 & 8.789\\
MiniSplatting/Hotdog & G05 & 107855 & 0.001276 & 0.005415 & 30.375 & 38.080 & 30.256\\
MiniSplatting/Hotdog & R & 107855 & 0.001817 & 0.001288 & 36.986 & 37.781 & 36.002\\
MiniSplatting/Lego & B0 & 230748 & 0.000811 & 0.067426 & 38.805 & 18.655 & 12.662\\
MiniSplatting/Lego & G05 & 230748 & 0.001301 & 0.001418 & 37.643 & 38.999 & 36.926\\
MiniSplatting/Lego & R & 230748 & 0.001061 & 0.001113 & 38.497 & 38.978 & 37.600\\
\bottomrule\end{longtable}}

\section{Native Attributes and Cross-Scene Method Characteristics}\label{app:attributes}

\subsection{Attribute definitions and analysis support}

The attribute matrix contains 806 states from 26 methods on 31 scenes, excluding HoGS. The count and deletion experiments retain their 27-method support (Appendices~\ref{app:resourceB} and~\ref{app:resourceE}). Let $o_i$ denote native activated opacity and $s_{ik}$ the three activated axis scales. State attributes are:

\begin{equation}
\bar o=\frac{1}{N}\sum_{i=1}^{N}o_i,\qquad
\bar s=\frac{1}{N}\sum_{i=1}^{N}\frac{s_{i1}+s_{i2}+s_{i3}}{3},\qquad
\bar a=\frac{1}{N_+}\sum_{i:\min_k s_{ik}>0}\frac{\max_k s_{ik}}{\min_k s_{ik}}.
\end{equation}

$N$ is the native Gaussian count, and $N_+$ counts primitives with a strictly positive minimum axis. Scale retains each method's native coordinates. The three-axis mean and largest-to-smallest axis ratio are computed per Gaussian before aggregation over the primitive population.

\subsection{Method, scene, and residual variation}

On each complete balanced matrix, $y_{ms}=\mu+u_m+v_s+e_{ms}$, where $u_m$ and $v_s$ are the method and scene mean deviations from the grand mean. PSNR and opacity use raw values; count, scale, and axis ratio use natural logarithms of the state values. The residual contains method--scene interaction and other unexplained variation.

{\footnotesize\setlength{\tabcolsep}{3pt}
\begin{longtable}{@{}lrrrrr@{}}
\caption{Complete variance decomposition; all shares are percentages.}\label{tab:attribute_variance}\\
\toprule Attribute & Methods & States & Method & Scene & Residual\\\midrule\endfirsthead
\toprule Attribute & Methods & States & Method & Scene & Residual\\\midrule\endhead
PSNR & 30 & 930 & 0.58 & 98.30 & 1.12\\
PSNR & 26 & 806 & 0.56 & 98.25 & 1.19\\
$\log$ Count & 26 & 806 & 30.83 & 63.73 & 5.44\\
Opacity & 26 & 806 & 83.46 & 6.80 & 9.74\\
$\log$ Scale & 26 & 806 & 31.25 & 38.59 & 30.16\\
$\log$ Axis ratio & 26 & 806 & 87.77 & 2.85 & 9.38\\
\bottomrule\end{longtable}}

\subsection{Leave-one-scene-out prediction}

Targets exclude the reference 3DGS, giving 775 predictions per attribute across 25 methods and 31 scenes. Count, scale, and axis ratio use the median log multiplier relative to 3DGS on the other 30 scenes; opacity uses the median difference:

\begin{equation}
\widehat x_{ms}=x_{0s}\exp\!\left[\operatorname*{median}_{t\ne s}\log\frac{x_{mt}}{x_{0t}}\right],\qquad
\widehat o_{ms}=o_{0s}+\operatorname*{median}_{t\ne s}(o_{mt}-o_{0t}).
\end{equation}

The reference baseline directly uses the measured 3DGS value in the held-out scene; the historical baseline uses the target method's median over the other scenes. Relative error is $|\widehat x-x|/|x|$. Rank correlation is computed within each scene over the 25 target methods.

{\footnotesize\setlength{\tabcolsep}{3pt}
\begin{longtable}{@{}llrrr@{}}
\caption{Complete attribute prediction errors (percent). Record medians and scene-equal means are reported separately.}\label{tab:attribute_prediction_full}\\
\toprule Attribute & Rule & Targets & Median error & Scene mean\\\midrule\endfirsthead
\toprule Attribute & Rule & Targets & Median error & Scene mean\\\midrule\endhead
Count & Method multiplier/difference & 775 & 14.01 & 23.70\\
Count & 3DGS reference & 775 & 35.59 & 106.85\\
Count & Historical median & 775 & 63.04 & 193.39\\
Opacity & Method multiplier/difference & 775 & 8.58 & 15.19\\
Opacity & 3DGS reference & 775 & 42.49 & 47.59\\
Opacity & Historical median & 775 & 9.78 & 18.41\\
Scale & Method multiplier/difference & 775 & 9.68 & 17.76\\
Scale & 3DGS reference & 775 & 17.58 & 26.44\\
Scale & Historical median & 775 & 31.27 & 71.51\\
Axis ratio & Method multiplier/difference & 775 & 68.52 & 146700221.62\\
Axis ratio & 3DGS reference & 775 & 100.00 & 15356.33\\
Axis ratio & Historical median & 775 & 73.77 & 22909905.63\\
\bottomrule\end{longtable}}

\subsection{Alternative axis-ratio summaries}

We compare three summaries of the per-Gaussian axis ratio $r_i=\max_k s_{ik}/\min_k s_{ik}$ on the same 806 states and valid primitive populations:
\begin{equation}
A=\frac{1}{N_+}\sum_i r_i,\qquad M=\operatorname*{median}_i r_i,\qquad L=\frac{1}{N_+}\sum_i\log r_i.
\end{equation}
Variance decomposition uses $\log A$, $\log M$, and $L$, respectively. Leave-one-scene-out prediction follows the same median log-multiplier protocol relative to 3DGS, using $\exp(L)$ for the mean-log summary. Each summary has 775 non-reference targets; the reported rank correlation is the median of 31 within-scene Spearman correlations over the 25 target methods.

\begin{table}[H]\centering\small
\caption{Axis-ratio regularities under alternative state-level summaries.}\label{tab:axis_ratio_robustness}
\begin{tabular}{@{}lrr@{}}
\toprule
Axis-ratio summary & LOSO rank $\rho$ & Method variance\\\midrule
Arithmetic mean & 0.9485 & 87.77\%\\
Per-Gaussian median & 0.9138 & 92.50\%\\
Mean log axis ratio & 0.9485 & 94.18\%\\
\bottomrule\end{tabular}\end{table}

For GaussianPro and PGSR, the largest 1\% of per-Gaussian axis ratios contribute scene-median shares of 89.0\% and 97.5\% of the within-state ratio sum, respectively, showing the arithmetic mean's strong sensitivity to the distribution tail. Yet their within-state median axis ratios, summarized by the median across 31 scenes, remain $4.48\times10^{10}$ and $7.26\times10^{10}$, respectively: extreme anisotropy also extends broadly through these Gaussian populations. The tail group contains the largest $\lceil0.01N_+\rceil$ ratios in each state.

\subsection{Attribute differences among close-PSNR pairs}

There are 5,995 unordered, unique same-scene method pairs with a PSNR gap at most 0.6 dB, covering 31 scenes. Count, scale, and axis ratio use the larger value divided by the smaller; opacity uses the absolute difference. The scene-equal empirical distribution gives every scene equal total weight and weights pairs equally within each scene; quantiles are obtained from this weighted empirical distribution.

{\footnotesize\setlength{\tabcolsep}{3pt}
\begin{longtable}{@{}lrrrr@{}}
\caption{Scene-equal attribute-gap distributions for close-PSNR method pairs.}\label{tab:attribute_close_pairs}\\
\toprule Gap & P25 & Median & P75 & P90\\\midrule\endfirsthead
\toprule Gap & P25 & Median & P75 & P90\\\midrule\endhead
Count ratio & 1.2275 & 1.7235 & 3.0260 & 5.8595\\
Opacity absolute gap & 0.0759 & 0.1589 & 0.2676 & 0.3875\\
Scale ratio & 1.1077 & 1.2667 & 1.6206 & 2.3152\\
Axis-ratio ratio & 3.4096 & 27.2324 & 2628.4627 & 1.315e+09\\
\bottomrule\end{longtable}}

\subsection{Complete cross-scene distributions}

The following tables summarize native attributes over the 31 scenes for each method, reporting the 25th, 50th, and 75th percentiles.

{\footnotesize\setlength{\tabcolsep}{5pt}
\begin{longtable}{@{}lrrrrrr@{}}
\caption{Count and opacity: native attribute distributions over 31 scenes.}\\
\toprule Method & \multicolumn{3}{c}{Count} & \multicolumn{3}{c}{Opacity}\\
 & P25 & Median & P75 & P25 & Median & P75\\\midrule\endfirsthead
\toprule Method & \multicolumn{3}{c}{Count} & \multicolumn{3}{c}{Opacity}\\
 & P25 & Median & P75 & P25 & Median & P75\\\midrule\endhead
3DGS-MCMC & 6.6353e+05 & 2e+06 & 4e+06 & 0.078764 & 0.10204 & 0.14216\\
SOGS & 3.0875e+05 & 1e+06 & 1.8079e+06 & 0.14345 & 0.17794 & 0.21857\\
LapisGS & 1.5175e+06 & 3.9438e+06 & 6.3339e+06 & 0.21995 & 0.24936 & 0.28361\\
3DGS & 5.2919e+05 & 1.0847e+06 & 2.4165e+06 & 0.23146 & 0.26278 & 0.29218\\
ReActGS & 7.8714e+05 & 2.5598e+06 & 3.7105e+06 & 0.28785 & 0.30562 & 0.33145\\
PixelGS & 1.4237e+06 & 4.1839e+06 & 6.1065e+06 & 0.30028 & 0.31381 & 0.33664\\
GSLPM & 4.9801e+05 & 1.2247e+06 & 2.6918e+06 & 0.2921 & 0.3253 & 0.38108\\
3DGS-DR & 3.4547e+05 & 8.0939e+05 & 1.9768e+06 & 0.29483 & 0.33925 & 0.38653\\
GaussianPro & 8.0559e+05 & 1.1413e+06 & 2.6941e+06 & 0.27365 & 0.32973 & 0.37558\\
OP-3DGS & 5.9104e+05 & 1.2619e+06 & 2.8108e+06 & 0.32086 & 0.37438 & 0.39395\\
SteepGS & 5.5764e+05 & 1.1867e+06 & 2.759e+06 & 0.34009 & 0.3825 & 0.40772\\
PUP 3D-GS & 5.9235e+05 & 1.2386e+06 & 2.8718e+06 & 0.33757 & 0.38208 & 0.40594\\
LightGaussian & 1.2685e+05 & 3.3011e+05 & 7.433e+05 & 0.39151 & 0.4186 & 0.45341\\
GES & 2.9457e+05 & 6.1199e+05 & 1.5302e+06 & 0.3905 & 0.42697 & 0.46837\\
Mip-Splatting & 9.0975e+05 & 2.6688e+06 & 5.6867e+06 & 0.39204 & 0.42405 & 0.49689\\
Opti3DGS & 3.2234e+05 & 8.7508e+05 & 1.6865e+06 & 0.41376 & 0.44518 & 0.48978\\
AnalyticSplatting & 5.3787e+05 & 1.3306e+06 & 2.97e+06 & 0.47604 & 0.51731 & 0.56282\\
AtomGS & 2.9885e+05 & 1.3116e+06 & 2.0711e+06 & 0.47669 & 0.5197 & 0.56535\\
PGSR & 4.6719e+05 & 9.7763e+05 & 2.1069e+06 & 0.47198 & 0.53456 & 0.57544\\
ConeGS & 1.4816e+05 & 3.3329e+05 & 5.7679e+05 & 0.45929 & 0.52476 & 0.57792\\
GHAP & 53392 & 1.1014e+05 & 2.4486e+05 & 0.54265 & 0.58195 & 0.61569\\
AbsGS & 4.2325e+05 & 1.091e+06 & 2.258e+06 & 0.56373 & 0.58875 & 0.63956\\
E-RankGS & 2.8279e+05 & 9.8314e+05 & 1.9556e+06 & 0.61446 & 0.66238 & 0.70875\\
GOF & 3.3495e+05 & 1.0641e+06 & 2.349e+06 & 0.61374 & 0.71546 & 0.78018\\
Mini-Splatting & 1.7072e+05 & 2.7934e+05 & 3.9551e+05 & 0.64905 & 0.70708 & 0.75773\\
RaDe-GS & 5.2593e+05 & 1.1298e+06 & 2.9574e+06 & 0.79099 & 0.82328 & 0.85652\\
\bottomrule\end{longtable}}

{\footnotesize\setlength{\tabcolsep}{5pt}
\begin{longtable}{@{}lrrrrrr@{}}
\caption{Scale and axis ratio: native attribute distributions over 31 scenes.}\\
\toprule Method & \multicolumn{3}{c}{Scale} & \multicolumn{3}{c}{Axis ratio}\\
 & P25 & Median & P75 & P25 & Median & P75\\\midrule\endfirsthead
\toprule Method & \multicolumn{3}{c}{Scale} & \multicolumn{3}{c}{Axis ratio}\\
 & P25 & Median & P75 & P25 & Median & P75\\\midrule\endhead
3DGS-MCMC & 0.0081259 & 0.010771 & 0.015534 & 4.7278e+06 & 1.2278e+07 & 4.1053e+07\\
SOGS & 0.010853 & 0.018202 & 0.023132 & 371.82 & 698.95 & 4049.3\\
LapisGS & 0.0065817 & 0.010686 & 0.0143 & 135.19 & 441.43 & 2667.8\\
3DGS & 0.0098528 & 0.015387 & 0.019427 & 525.79 & 1107.7 & 3059.1\\
ReActGS & 0.010148 & 0.014979 & 0.019745 & 446.85 & 796.16 & 2290.7\\
PixelGS & 0.0073592 & 0.011141 & 0.014571 & 403.46 & 558.69 & 2215.6\\
GSLPM & 0.0097804 & 0.015282 & 0.018707 & 1621.1 & 4614.1 & 18240\\
3DGS-DR & 0.011335 & 0.018298 & 0.021794 & 1.2489e+05 & 3.3028e+05 & 2.7329e+06\\
GaussianPro & 0.0085603 & 0.013313 & 0.01666 & 1.0869e+11 & 1.2037e+12 & 5.1009e+13\\
OP-3DGS & 0.008577 & 0.013578 & 0.016662 & 522.3 & 1729.1 & 8265.7\\
SteepGS & 0.0090836 & 0.01414 & 0.016479 & 463.43 & 944.98 & 5698.4\\
PUP 3D-GS & 0.0089003 & 0.013898 & 0.016865 & 422.76 & 811.21 & 4088.9\\
LightGaussian & 0.026763 & 0.044707 & 0.051626 & 25.368 & 38.707 & 54.552\\
GES & 0.010572 & 0.015849 & 0.01901 & 559.33 & 2371.9 & 14024\\
Mip-Splatting & 0.0088335 & 0.013561 & 0.017472 & 18.355 & 20.531 & 26.63\\
Opti3DGS & 0.010266 & 0.016551 & 0.018945 & 7188.1 & 11117 & 30354\\
AnalyticSplatting & 0.0095868 & 0.01442 & 0.018052 & 19.04 & 23.47 & 26.213\\
AtomGS & 0.0099297 & 0.013939 & 0.020161 & 361.08 & 989.37 & 22898\\
PGSR & 0.0063992 & 0.0088167 & 0.014302 & 4.3734e+12 & 1.4797e+13 & 1.3036e+14\\
ConeGS & 0.011281 & 0.035628 & 5.2825 & 66.021 & 87.835 & 463.9\\
GHAP & 0.016851 & 0.030405 & 0.037774 & 50.711 & 66.539 & 133.53\\
AbsGS & 0.0069234 & 0.010612 & 0.014441 & 17265 & 64498 & 2.99e+05\\
E-RankGS & 0.010782 & 0.019295 & 0.023505 & 6.5771 & 7.7564 & 8.479\\
GOF & 0.0095768 & 0.01679 & 0.021356 & 23.861 & 32.164 & 48.965\\
Mini-Splatting & 0.012615 & 0.02076 & 0.030139 & 13.782 & 18.529 & 37.473\\
RaDe-GS & 0.0073707 & 0.017779 & 0.033323 & 68.496 & 92.367 & 123.28\\
\bottomrule\end{longtable}}

\end{document}